\documentclass[10pt,twocolumn,letterpaper]{article}
\usepackage[pagenumbers]{cvpr}
\usepackage{amsmath,amsfonts,bm}

\def\eqref#1{equation~\ref{#1}}
\def\1{\bm{1}}

\DeclareMathAlphabet{\mathsfit}{\encodingdefault}{\sfdefault}{m}{sl}
\SetMathAlphabet{\mathsfit}{bold}{\encodingdefault}{\sfdefault}{bx}{n}

\usepackage{graphicx,booktabs,amsmath}
\usepackage{tikz,pgfplots}
\usepackage{graphicx}
\usepackage{adjustbox,amssymb,listings}
\usepackage{marvosym}   % 提供 \Letter 信封符号 [0.6.9]
\pgfplotsset{compat=1.17}
\definecolor{cvprblue}{rgb}{0.21,0.49,0.74}
\usepackage[breaklinks,colorlinks,allcolors=cvprblue]{hyperref}
\title{SceneCompiler: Build Less, See Better for Token-Efficient Spatial Reasoning over Videos}
\author{%
  Yiming Zhang\textsuperscript{1,2,*}\quad
  Yixiang Hu\textsuperscript{1,*}\quad
  Peijun Dong\textsuperscript{2}\quad
  Shaofeng Zhang\textsuperscript{3}\\
  Yuan Liu\textsuperscript{4}\quad
  Hongjie Zhang\textsuperscript{5}\quad
  Xue Yang\textsuperscript{1}\quad
  Zhihang Zhong\textsuperscript{1,\Letter}\\[3pt]
  \small\textsuperscript{1}Shanghai Jiao Tong University\quad
  \textsuperscript{2}Cornell University\quad
  \small\textsuperscript{3}University of Science and Technology of China\\
  \small\textsuperscript{4}The Hong Kong University of Science and Technology\quad
  \textsuperscript{5}Shanghai Artificial Intelligence Laboratory\\
  \small\textsuperscript{*}Co-first authors,~\textsuperscript{\Letter}Corresponding author (\href{zhongzhihang@sjtu.edu.cn}{\texttt{zhongzhihang@sjtu.edu.cn}})%
  \\[3pt]
  \small\textbf{Project Page:} \url{https://visionary-laboratory.github.io/SceneCompiler/}%
}

\newcommand{\scCaseImage}[2]{%
  \IfFileExists{#1}{%
    \includegraphics[
      width=\linewidth,
      height=28mm,
      keepaspectratio
    ]{#1}%
  }{%
    \fbox{\parbox[c][27mm][c]{%
      \dimexpr\linewidth-2\fboxsep-2\fboxrule\relax
    }{\centering\footnotesize #2}}%
  }%
}

\newcommand{\scCaseRow}[9]{%
  \noindent
  \begin{minipage}[c]{0.30\linewidth}
    \raggedright\small
    \textbf{#1}\par
    {\footnotesize #2\par}
    \smallskip
    #3\par
    \smallskip
    \textbf{Direct QA:} #4\par
    \textbf{Ours:} #5\par
    \textbf{Ground truth:} #6
  \end{minipage}\hfill
  \begin{minipage}[c]{0.35\linewidth}
    \centering
    \scCaseImage{#7}{Source frames with timestamps}
  \end{minipage}\hfill
  \begin{minipage}[c]{0.32\linewidth}
    \centering
    \scCaseImage{#8}{Selected rendered view}
  \end{minipage}\par
  \smallskip
  {\footnotesize\textit{Visual evidence.} #9\par}%
}

\newlength{\scRevsiPlotHeight}
\newcommand{\scRevsiPlot}[2]{%
  \IfFileExists{#1}{%
    \includegraphics[width=\linewidth,height=\scRevsiPlotHeight]{#1}%
  }{%
    \fbox{%
      \parbox[c][\dimexpr\scRevsiPlotHeight-2\fboxsep-2\fboxrule\relax][c]{%
        \dimexpr\linewidth-2\fboxsep-2\fboxrule\relax
      }{\centering\small ReVSI score\\[3pt]vs.\\[3pt]#2}%
    }%
  }%
}

\begin{document}

\twocolumn[{%
\renewcommand\twocolumn[1][]{#1}%
\maketitle
\begin{center}
\begin{minipage}{0.98\textwidth}
\centering
\includegraphics[width=1\linewidth]{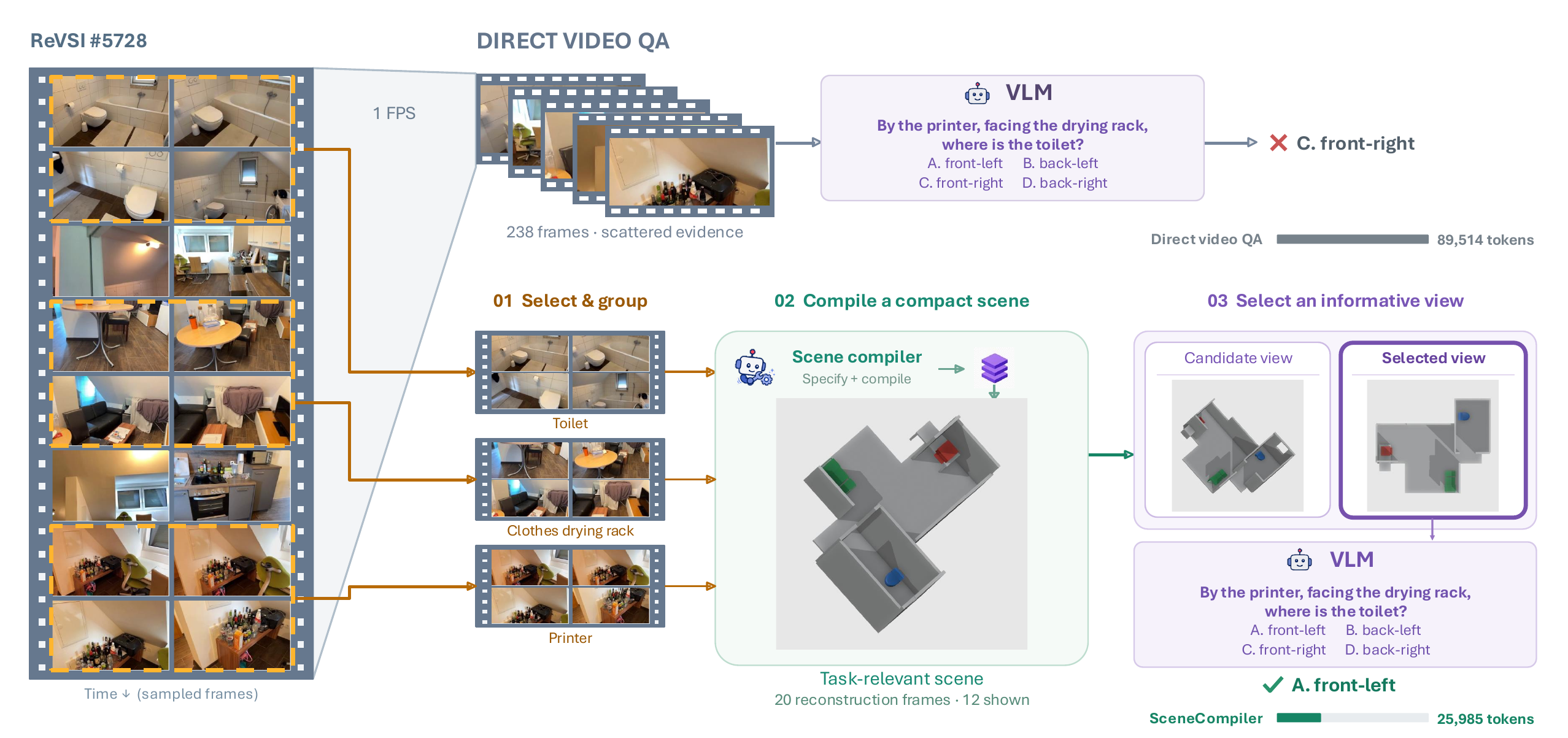}
\expandafter\def\csname @captype\endcsname{figure}
\vspace{-7mm}
\caption{\textbf{SceneCompiler resolves relative direction from scattered video observations.} For ReVSI case 5728, the question asks where the toilet lies when standing by the printer and facing the drying rack. Direct video QA predicts front-right; SceneCompiler reconstructs the relevant scene and answers front-left from a selected overhead view.}
\label{fig:teaser}
\end{minipage}
\end{center}
\vspace{0.3em}
}]

\begin{abstract}
Answering spatial questions from monocular video requires inferring
3D relationships from a sequence of partial 2D views. The evidence
for a question is scattered across time and viewpoints, so a model
must identify the relevant observations and relate them in a common
reference frame. Processing the entire video to gather this evidence
consumes a large token budget, even though many frames add
little new spatial information. We propose SceneCompiler, a
training-free framework that answers spatial questions by building
only the part of the scene that a question needs. Given a question,
SceneCompiler selects a few frames that capture the relevant objects
and their surroundings, compiles them into a simplified executable 3D
scene, and renders the scene from viewpoints that expose the queried
spatial relationships to a vision-language model (VLM). Across GPT,
Gemini, and Qwen backbones on ReVSI and MMSI-Video-Bench,
SceneCompiler achieves higher accuracy than direct video QA at
roughly one third of its end-to-end inference cost. It also matches
or exceeds the accuracy of the strongest training-free methods
evaluated, at a fraction of their cost.
\end{abstract}

\vspace{-5mm}
\section{Introduction}

Answering spatial questions from monocular video requires relating
partial observations in a common 3D reference
frame~\cite{sc_tis,sc_mmsivideo}. As the camera moves, objects
relevant to a question may appear at different times and from
different viewpoints. Inferring their spatial relationships requires
enough overlap between views to establish how the objects are
positioned relative to one another. Denser frame
sampling can preserve this overlap, but it also spends tokens on
nearly identical frames~\cite{sc_tis,sc_mmsivideo,sc_videotree,sc_fastvid}.
Moreover, increasing the sampling rate cannot reveal a viewpoint
outside the recorded camera
trajectory~\cite{sc_rere,sc_think3d,sc_vantage}. The challenge is to
retain enough visual evidence to recover the relevant geometry and
present it from a viewpoint suited to the question.

To improve accuracy while reducing inference cost, we propose
\textbf{SceneCompiler} (Figure~\ref{fig:teaser}), a training-free
framework for spatial question answering from monocular video. Given
a question, SceneCompiler adaptively selects a few frames that capture
the relevant objects and provide sufficient overlap to relate their
positions across views. Guided by object tracks and estimated camera
poses, a VLM places simplified 3D primitives for these objects in a
shared coordinate system, and a fixed compiler builds them into an
executable 3D scene. This scene can be rendered from viewpoints
beyond those captured in the video~\cite{sc_think3d,sc_vantage}.
SceneCompiler selects a viewpoint that makes the queried spatial
relationship visible and passes the rendered image to a
vision-language model (VLM) to answer the question.

We evaluate SceneCompiler on ReVSI and
MMSI-Video-Bench~\cite{sc_revsi,sc_mmsivideo} with GPT, Gemini, and
Qwen backbones, comparing it with direct video QA at multiple frame
sampling rates and with recent training-free spatial reasoning
methods. Four ablations examine the contributions of adaptive frame
selection, cross-peak grouping, 3D reconstruction, and viewpoint
selection; the reconstruction ablation uses the same selected frames
in both conditions to isolate the benefit of reconstructing the scene.

Our contributions are threefold.
\begin{itemize}
    \item \textbf{Question-guided frame selection for 3D reconstruction.}
    SceneCompiler selects a few frames that capture the objects
    relevant to the question, retaining enough overlap across views to
    place those objects in a common 3D reference frame. This reduces
    redundant visual input while preserving the evidence needed for
    reconstruction.

    \item \textbf{Spatial reasoning from a question-specific viewpoint.}
    SceneCompiler uses object tracks and estimated camera poses to
    construct an executable 3D scene. It renders the scene from a
    viewpoint chosen for the question, allowing a VLM to inspect the
    spatial relationships among objects observed at different times.

    \item \textbf{Higher accuracy at lower end-to-end inference cost.}
    Across GPT, Gemini, and Qwen backbones, SceneCompiler achieves
    higher accuracy than direct video QA at every frame sampling rate
    we test, at roughly one third of the end-to-end inference cost of
    the best-performing rate. It also matches or exceeds the accuracy
    of the strongest training-free methods evaluated on ReVSI and
    MMSI-Video-Bench, at a fraction of their cost.
\end{itemize}

\section{Related Work}
\label{sec:related_work}

\subsection{Spatial Reasoning from Videos}
Video spatial reasoning requires integrating object identities, geometry, reference frames, and temporal evidence across observations. Thinking in Space introduces VSI-Bench and investigates cognitive maps for spatial reasoning \cite{sc_tis}. MMSI-Video-Bench extends evaluation to motion, planning, prediction, and cross-video reasoning \cite{sc_mmsivideo}, while STI-Bench assesses static and dynamic spatial-temporal understanding \cite{sc_sti}. One line of work develops these capabilities through training. SpaceR uses spatially guided reinforcement learning \cite{sc_spacer}; SpatialSpeak connects reconstruction-oriented supervision with spatial chain-of-thought learning \cite{sc_spatialspeak}; and Render to Reason uses novel-view semantic prediction as a training objective \cite{sc_r2r}. Our focus is the inference-time construction and presentation of spatial evidence, which complements advances in the underlying reasoning model.

\subsection{Explicit Spatial Representations and Tools}

Explicit geometry provides a reusable interface between visual
perception and spatial reasoning. Geometry estimators such as VGGT
recover camera and scene structure from images~\cite{sc_vggt}.
Building on spatial representations, GraFT supplies symbolic
measurements, bird's-eye views, and selected egocentric
observations~\cite{sc_graft}. DeSpatial addresses consistency between
geometric predictions and object identities~\cite{sc_despatial}, and
ViSRA organizes expert perception tools for video spatial
reasoning~\cite{sc_visra}. These approaches highlight that the
reliability of the spatial evidence is as important as the subsequent
reasoning.
Recent agents also study how models interact with that evidence.
SpatialClaw uses a persistent Python environment for iterative
perception, computation, and visualization~\cite{sc_spatialclaw}.
S-Agent~2.0 emphasizes persistent scene memory and interpretable tool
readings~\cite{sc_sagent2}, while CROSS provides typed operators for
measurements, reference frames, and temporal state~\cite{sc_cross}.
Skill-3D evolves scene-aware skills for agentic 3D spatial
reasoning~\cite{sc_skill3d}, and pySpatial generates 3D visual
programs for zero-shot spatial reasoning~\cite{sc_pyspatial}.
Programmatic reconstruction offers another interface: BVB evaluates
agents that reconstruct videos as executable Blender
scenes~\cite{sc_bvb}. SceneCompiler builds on this precedent and
studies selective scene construction for downstream questions. Our
contribution concerns which evidence is constructed and how it is
read out, rather than executable scenes alone: instead of querying
tools step by step, SceneCompiler compiles the question-relevant scene
once and presents it as rendered views.

\subsection{Efficient Evidence and Viewpoint Selection}
Video inference can reduce redundant processing by selecting or reorganizing observed evidence. See\&Trek combines semantically diverse frame sampling with motion cues \cite{sc_seetrek}; Structured Video Prompting adds spatial and temporal markers to input frames \cite{sc_svp}. VideoTree constructs a query-adaptive hierarchy \cite{sc_videotree}, while FastVID prunes token costs using temporal segmentation and density \cite{sc_fastvid}. These methods motivate a direct selected-frame baseline: improvements from scene construction should be distinguished from improvements due to the input selection alone.
Complementary evidence can also be rendered from reconstructed geometry. ReRe verifies an initial answer using a new-view video \cite{sc_rere}. Think3D supports interactive exploration of reconstructed space \cite{sc_think3d}, Vantage plans question-relevant views with a VLM and geometric reprojection \cite{sc_vantage}, and CoV combines anchor-view selection with camera actions in an existing scene \cite{sc_cov}. These methods establish strong precedents for viewpoint-based reasoning. SceneCompiler combines selective construction with geometric view selection conditioned on the objects referenced in the question, and targets answer quality under a budget that covers both construction and answering.

\begin{figure*}[t!]
    \centering
    \includegraphics[width=\textwidth]{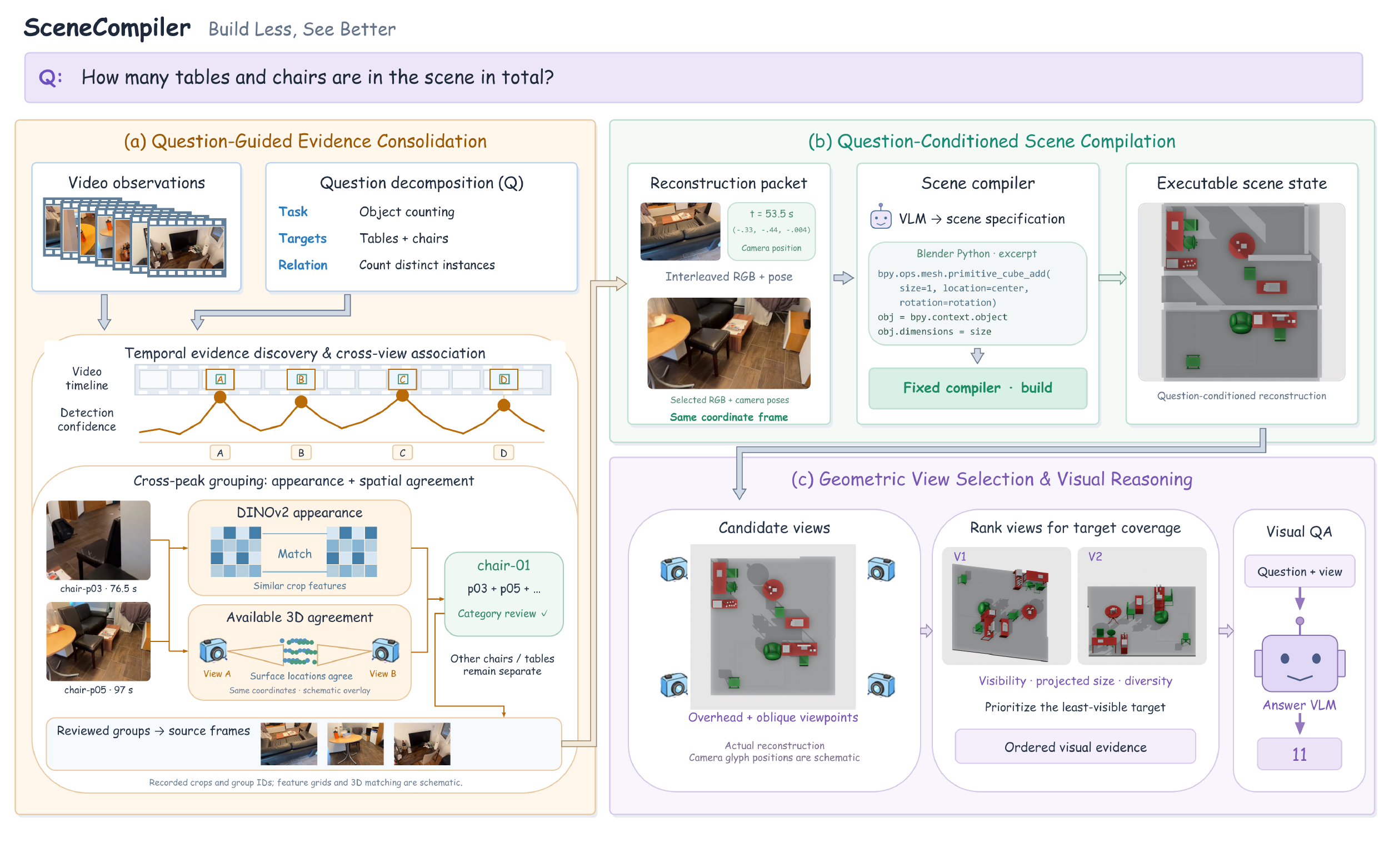}
    \vspace{-10mm}
    \caption{\textbf{Overview of SceneCompiler.}
    (a) Question-guided sampling and cross-peak grouping consolidate repeated observations into representative evidence.
    (b) A VLM specifies question-relevant geometry in a shared coordinate system, which a fixed compiler builds into an executable 3D scene.
    (c) Geometric view selection exposes the target objects for VLM answering. The example counts tables and chairs; matching cues and camera placements are schematic.}
    \vspace{-4mm}
    \label{fig:design}
\end{figure*}

\section{Method}
\label{sec:method}

Given a monocular video $V$ and a spatial question $q$, SceneCompiler
selects a set of source frames $\mathcal{I}_q$, reconstructs the geometry needed
to answer $q$, and renders the reconstructed scene $\mathcal{S}$ from
one or more viewpoints (Figure~\ref{fig:design}). The question guides
all three stages: it determines which observations to retain, which
scene properties to represent, and which objects must be visible in
the rendered views. Every stage uses pretrained models or fixed
geometric rules, so the pipeline requires no task-specific training.

\subsection{Adaptive Frame Sampling}
\label{sec:sampling}

\paragraph{Question-conditioned detection and motion estimation.}
Given a video $V$ and a question $q$, we first extract the relevant
object-category keys $\mathcal{K}_q$ using a function $f$.
We sample $T$ frames $\{I_t\}_{t=1}^{T}$ at 2 FPS and apply
MM-Grounding-DINO~\cite{sc_mmgroundingdino} to detect these categories in each frame.
We also compute dense optical flow between consecutive sampled
frames using the Farneb\"ack algorithm~\cite{sc_farneback}. We denote the detection
and optical-flow operations by $g$ and $\phi$, respectively.
For frame $I_t$, the detection set $D_t$ contains $n_t$ detections,
each represented by its category $c_t^i$, bounding box $B_t^i$,
and confidence $d_t^i$. The flow field $F_t$ gives pixel
displacements from $I_t$ to $I_{t+1}$. The resulting detection
sequence $\mathcal{D}_q$ and flow sequence $\mathcal{F}$ are
\begin{equation}
\begin{aligned}
    \mathcal{K}_q &= f(q), \\
    \mathcal{D}_q &= \{D_t\}_{t=1}^{T},
    & D_t &= g(I_t,\mathcal{K}_q)
           = \{(c_t^i,B_t^i,d_t^i)\}_{i=1}^{n_t}, \\
    \mathcal{F} &= \{F_t\}_{t=1}^{T-1},
    & F_t &= \phi(I_t,I_{t+1}).
\end{aligned}
\label{eq:sc-detection-motion}
\end{equation}
For example, let $q$ be ``If I stand by the knife holder and face
the kitchen sink, is the microwave to my left, right, or back?''
Then $\mathcal{K}_q=\{\texttt{knife holder},\texttt{kitchen sink},
\texttt{microwave}\}$. If MM-Grounding-DINO detects a microwave
in frame $I_t$, then $(c_t^i,B_t^i,d_t^i)\in D_t$ with
$c_t^i=\texttt{microwave}$, where $B_t^i$ and $d_t^i$ specify
its bounding box and detection confidence.
Independently, $F_t=\phi(I_t,I_{t+1})$ records dense pixel
displacements between the two frames, without using
$\mathcal{K}_q$ or the detections in $D_t$.

\paragraph{Tracklets and visibility peaks.}
We start with an empty set of tracklets and process the frames
in order, from $t=1$ to $T$. A tracklet $\mathcal{P}_k$ records
a sequence of detections, where $(t,i)$ denotes detection $i$
in frame $I_t$. A tracklet can start in any frame. Whenever
there are no active tracklets, we proceed directly to the
update step.

\begin{enumerate}
    \item \emph{Predict.}
Suppose a tracklet was matched to detection $j$ in frame
$I_{t-1}$. We predict its location in $I_t$ by translating
the observed box $B_{t-1}^j$ by the median optical flow
inside that box,
\begin{equation}
    \widehat{B}_{t-1\to t}^{\,j}
    = \operatorname{shift}\!\left(
        B_{t-1}^j,\,
        \operatorname*{median}_{\mathbf{u}\in B_{t-1}^j}
        F_{t-1}(\mathbf{u})
    \right).
    \label{eq:sc-tracklet-predict}
\end{equation}
During a brief detection gap, we apply the same operation
to the tracklet's most recent predicted box.

\item \emph{Match.}
For each detection $i$ of the same category in $I_t$, we
compare its observed box $B_t^i$ with the predicted box
using their intersection over union,
\begin{equation}
    s_{ji}
    = \frac{|\widehat{B}_{t-1\to t}^{\,j}\cap B_t^i|}
           {|\widehat{B}_{t-1\to t}^{\,j}\cup B_t^i|}.
    \label{eq:sc-tracklet-match}
\end{equation}
Among pairs with sufficient overlap and compatible box sizes,
we match those with the highest $s_{ji}$ first, assigning
each tracklet and each detection at most once.

    \item \emph{Update.}
    We retain candidate pairs $(j,i)$ whose overlap score satisfies
    $s_{ji}\geq\tau$ and process them in descending score order.
    If detection $i$ and the tracklet $\mathcal{P}_k$ that produced
    prediction $j$ are both unassigned, we append $(t,i)$ to
    $\mathcal{P}_k$ and mark both as assigned. After this pass,
    each unmatched detection $i$ starts a new tracklet with
    $(t,i)$ as its first observation. In both cases, $B_t^i$
    becomes the tracklet's current box for the next prediction.
    An existing tracklet that receives no match carries its
    predicted box forward across a brief detection gap.
\end{enumerate}
Let $M$ be the number of retained tracklets. For each tracklet
$\mathcal{P}_k$, we select its highest-confidence detection,
\begin{equation}
    (t_k^\star,i_k^\star)
    \in \arg\max_{(t,i)\in\mathcal{P}_k} d_t^i,
    \qquad k=1,\ldots,M.
    \label{eq:sc-tracklets-peaks}
\end{equation}
This yields $M$ visibility peaks, one per tracklet. For the few questions that involve no objects, such as room size,
this detection-driven sampling does not apply; we instead sample
frames that cover as much of the recorded space as possible. The
supplementary material analyzes each question type.

\subsection{Question-Conditioned 3D Reconstruction}
\label{sec:assembly}

\paragraph{Cross-peak grouping and VLM review.}
The $M$ tracklets from Section~\ref{sec:sampling} yield one
visibility peak each. When the camera revisits an object, several
of these peaks may correspond to the same physical instance.
For tracklet $\mathcal{P}_k$, let $\mathcal{O}_k$ denote the
object observations collected from its peak frame $I_{t_k^\star}$
and the selected neighboring frames. As in the tracking step,
an observation $u=(t,i)$ refers to detection $i$ in frame $I_t$,
with category $c_t^i$ and bounding box $B_t^i$.
For two observations $u$ and $v$ of the same category, let
$s_{\mathrm{DINO}}(u,v)$ denote the cosine similarity of the
DINOv2~\cite{sc_dinov2} features extracted from their image crops. To compare
their locations, we use the camera poses and sparse 3D points
estimated by LingBot~\cite{sc_lingbotmap} to identify the visible surface points
that project into each detection box. We compare the centers
of the two point sets and the nearest-neighbor distances between
their surfaces. To assess whether detections $u$ and $v$ correspond to an object at the same 3D location, we compare the distance between their
estimated surface centers and the bidirectional nearest-neighbor
distances between their visible surface points. The geometry-aware
score $s_{\mathrm{3D}}(u,v)$ combines this spatial evidence with
the DINOv2 similarity of the two image crops. We weight this score
by the reliability of the 3D evidence to obtain the observation
similarity
\begin{equation}
    a(u,v)
    = (1-r_{uv})\,s_{\mathrm{DINO}}(u,v)
      + r_{uv}\,s_{\mathrm{3D}}(u,v),
    \label{eq:sc-observation-similarity}
\end{equation}
where $r_{uv}\in[0,1]$ is the geometric mean of the quality
scores of the two observed surfaces. If too few connected 3D
points project into either box to estimate its visible surface,
we set $r_{uv}=0$ and use appearance alone. For two peaks $k$
and $\ell$ of the same category, let
$\mathcal{V}_{k\ell}\subseteq\mathcal{O}_k\times\mathcal{O}_\ell$
contain the observation pairs for which both crops have appearance
features. When this set is nonempty, the peak similarity is
\begin{equation}
    A_{k\ell}
    = \max_{(u,v)\in\mathcal{V}_{k\ell}} a(u,v).
    \label{eq:sc-cross-peak-grouping}
\end{equation}
Starting with one cluster per peak, we process peak pairs in
descending order of $A_{k\ell}$ and merge their clusters when
the score meets the grouping threshold. A merge is blocked if
it would join detections that appear as distinct objects in
the same frame or are consistently separated in 3D. Denote the
resulting $J$ clusters by $\mathcal{E}_1,\ldots,\mathcal{E}_J$,
where $k\in\mathcal{E}_j$ means that peak $k$ belongs to cluster
$j$. For each $\mathcal{E}_j$, a VLM inspects a representative frame and its detection crop. We retain the cluster if
the VLM confirms the proposed object category.

\paragraph{Reconstructing the scene from the reviewed clusters.}
For each retained cluster $\mathcal{E}_j$, we pool the observations
from its member peaks, $\bigcup_{k\in\mathcal{E}_j}\mathcal{O}_k$,
and select source frames from different camera poses. Combining
these frames across the retained clusters and filtering closely
spaced frames gives $\mathcal{I}_q$, the set of source frames passed to
reconstruction. For each detection with usable 3D evidence, we
estimate a point on its visible surface by taking the coordinate-wise
median of the corresponding 3D points. Within $\mathcal{E}_j$,
the quality-weighted median of these estimates gives a surface
anchor $\mathbf{a}_j$ in the coordinate system of the camera
trajectory. The reconstruction VLM receives the question $q$,
the frames in $\mathcal{I}_q$, their detection boxes and camera poses, and
the available cluster anchors. It uses the images to determine
which clusters depict the same object and the anchors to guide
placement in the shared coordinate system. For each inferred
object instance $n$, the VLM specifies its category $c_n$,
position $\mathbf{p}_n$, orientation $\mathbf{R}_n$, and local
geometry $\mathcal{G}_n$. A single geometric primitive represents
the object by default. The VLM adds parts when they affect the
requested relation or measurement, such as a protrusion that
determines an object's longest dimension. It also specifies the
observed structural geometry $\mathcal{A}$, including floors and
walls. Given these parameters for all $N$ inferred instances,
a fixed compiler validates them and builds the executable Blender
scene $\mathcal{S}$,
\begin{equation}
    \mathcal{S}
    = \operatorname{Compile}\!\left(
        \mathcal{A},
        \{(c_n,\mathbf{p}_n,\mathbf{R}_n,\mathcal{G}_n)\}_{n=1}^{N}
      \right).
    \label{eq:sc-scene-specification}
\end{equation}
\subsection{Question-Conditioned Viewpoint Selection}
\label{sec:views}

\paragraph{Selecting views for the question.}
We render the reconstructed scene $\mathcal{S}$ from an overhead
view and a set of oblique views with different camera headings.
For an object-centric question $q$, we score each candidate view
$\pi$ by how clearly it shows the target instances referenced in $q$.
For each target $n$, we project the bounding boxes of its parts
onto the image plane and estimate the fraction visible after
accounting for occlusion by closer geometry. The resulting score
$Q_n(\pi)$ also accounts for projected size, since a visible target
may occupy too little of the image to inspect. For a set of views
$\Pi$ and target instances $\mathcal{N}_q$, the coverage of the
least visible target is
\begin{equation}
    \Gamma(\Pi;q)
    = \min_{n\in\mathcal{N}_q}\max_{\pi\in\Pi} Q_n(\pi).
    \label{eq:sc-view-coverage}
\end{equation}
We give this term the greatest weight when ranking views, while
also rewarding average target visibility and diversity of camera
directions. This favors an additional view that reveals a target
obscured in earlier views. For route planning, we start with an
overhead view that preserves walls and passages. For room-area
questions, we select views that expose the reconstructed floor
boundary.

\paragraph{Answering from the selected views.}
The answer VLM first receives the question $q$ and the highest-ranked
rendered view. This view places observations from different times in
a common frame and shows them from a viewpoint chosen for the
question, so the queried relation can be read from a single image
rather than inferred across frames. Because the compiled scene has no
metric calibration, the VLM converts distances and areas to metric
units by using familiar objects in the scene as scale references. The
simplified geometry, however, abstracts away appearance details that
matter when the answer depends on an object's exact extent. In such
cases, the rendered view indicates the object's overall shape and
proportions, and we pair it with an original frame from
$\mathcal{I}_q$ in which the object appears large and is detected
with high confidence. The VLM relies on this frame for fine detail
and absolute scale, and favors it wherever it disagrees with the
simplified geometry. To keep the cost low, we add evidence only when
needed. If the current images are insufficient, we append the
next-ranked view, together with further original frames from
different times where appearance matters, and present all images
received so far together, so that the VLM can compare the same
objects across viewpoints.

\begin{table*}[t]
\centering
\caption{QA performance and token cost on the subset of
ReVSI~\cite{sc_revsi} with videos longer than 3 minutes. Score is the
unweighted mean of seven task scores on a 0--100 scale: the four
numerical tasks use mean relative accuracy, and the three
multiple-choice tasks use accuracy. Token cost is the mean
per-question value of input tokens plus five times output tokens, in
thousands, summed over all VLM calls. The setting in parentheses
after each backbone is its reasoning effort. Each FPS column reports
direct video QA, followed in parentheses by SceneCompiler's score
gain ($S_{\text{ours}}-S_f$, in points) or token cost ratio
($T_{\text{ours}}/T_f$); a ratio below 1 means that SceneCompiler has
lower token cost.}
\label{tab:revsi_qa_tokens}
\footnotesize
\setlength{\tabcolsep}{3pt}
\begin{tabular*}{\textwidth}{@{\extracolsep{\fill}}llrrrrr@{}}
\toprule
& & & \multicolumn{4}{c}{\textbf{Direct video QA}} \\
\cmidrule(l){4-7}
\textbf{Backbone} & \textbf{Metric} & \textbf{Ours}
& \textbf{2 FPS} & \textbf{1 FPS}
& \textbf{0.5 FPS} & \textbf{0.25 FPS} \\
\midrule
GPT-6 Astra (high)
  & Score & \textbf{87.66}
  & $83.59\,(+4.07)$ & $84.86\,(+2.80)$
  & $81.31\,(+6.35)$ & $76.60\,(+11.06)$ \\
  & Token Cost (k)& 35.70
  & $232.51\,(0.15\times)$ & $117.74\,(0.30\times)$
  & $59.32\,(0.60\times)$  & $30.15\,(1.18\times)$ \\
\addlinespace[4pt]
Gemini 3.8 Flash (medium)
  & Score & \textbf{85.28}
  & $81.16\,(+4.12)$ & $80.91\,(+4.37)$
  & $77.12\,(+8.16)$ & $74.30\,(+10.98)$ \\
  & Token Cost (k)& 133.72
  & $580.77\,(0.23\times)$ & $303.62\,(0.44\times)$
  & $174.93\,(0.76\times)$ & $110.71\,(1.21\times)$ \\
\addlinespace[4pt]
Qwen3.8-27B (xhigh)
  & Score & \textbf{60.34}
  & $56.62\,(+3.72)$ & $57.60\,(+2.74)$
  & $53.88\,(+6.46)$ & $57.17\,(+3.17)$ \\
  & Token Cost (k)& 41.22
  & $143.94\,(0.29\times)$ & $84.96\,(0.49\times)$
  & $47.84\,(0.86\times)$  & $36.87\,(1.12\times)$ \\
\bottomrule
\end{tabular*}
\end{table*}

\begin{table*}[t]
\centering
\caption{QA performance and token cost on the subset of
MMSI-Video-Bench~\cite{sc_mmsivideo} with videos longer than
2 minutes. Accuracy is the percentage of the 197 evaluated questions
answered correctly, with failed responses counted as incorrect. Token
cost and the reasoning-effort settings are defined as in
Table~\ref{tab:revsi_qa_tokens}. Each FPS column reports direct video
QA, followed in parentheses by SceneCompiler's accuracy gain
($S_{\text{ours}}-S_f$, in percentage points) or token cost ratio
($T_{\text{ours}}/T_f$); a ratio below 1 means that SceneCompiler has
lower token cost.}
\label{tab:mmsi_qa_tokens}
\footnotesize
\setlength{\tabcolsep}{3pt}
\begin{tabular*}{\textwidth}{@{\extracolsep{\fill}}llrrrrr@{}}
\toprule
& & & \multicolumn{4}{c}{\textbf{Direct video QA}} \\
\cmidrule(l){4-7}
\textbf{Backbone} & \textbf{Metric} & \textbf{Ours}
& \textbf{2 FPS} & \textbf{1 FPS}
& \textbf{0.5 FPS} & \textbf{0.25 FPS} \\
\midrule
GPT-6 Astra (high)
  & Accuracy (\%) & \textbf{81.73}
  & $76.14\,(+5.59)$ & $77.16\,(+4.57)$
  & $71.57\,(+10.16)$ & $67.01\,(+14.72)$ \\
  & Token Cost (k)& 21.24
  & $124.11\,(0.17\times)$ & $63.84\,(0.33\times)$
  & $33.13\,(0.64\times)$  & $17.86\,(1.19\times)$ \\
\addlinespace[4pt]
Gemini 3.8 Flash (medium)
  & Accuracy (\%) & \textbf{65.99}
  & $61.42\,(+4.57)$ & $60.91\,(+5.08)$
  & $58.38\,(+7.61)$ & $55.84\,(+10.15)$ \\
  & Token Cost (k) & 97.85
  & $433.57\,(0.23\times)$ & $226.19\,(0.43\times)$
  & $125.72\,(0.78\times)$ & $74.31\,(1.32\times)$ \\
\addlinespace[4pt]
Qwen3.8-27B (xhigh)
  & Accuracy (\%) & \textbf{58.38}
  & $48.73\,(+9.65)$ & $50.25\,(+8.13)$
  & $47.72\,(+10.66)$ & $44.67\,(+13.71)$ \\
  & Token Cost (k)& 63.01
  & $143.10\,(0.44\times)$ & $96.01\,(0.66\times)$
  & $70.40\,(0.90\times)$  & $57.51\,(1.10\times)$ \\
\bottomrule
\end{tabular*}
\end{table*}

\section{Experiments}
\label {sec:exps}

\begin{figure*}[t!]
\centering

\begin{minipage}[c][0.91\textheight][s]{\textwidth}

  \noindent
  \begin{minipage}{0.28\linewidth}
    \small\bfseries Question and predictions
  \end{minipage}\hfill
  \begin{minipage}{0.40\linewidth}
    \centering\small\bfseries Source frames
  \end{minipage}\hfill
  \begin{minipage}{0.30\linewidth}
    \centering\small\bfseries SceneCompiler view
  \end{minipage}
  \par\smallskip\hrule\vfill

    \scCaseRow
      {(a) Object counting}
      {Direct QA: Astra, 1 FPS}
      {How many tables and chairs are in the scene in total?}
      {49}
      {76}
      {73}
      {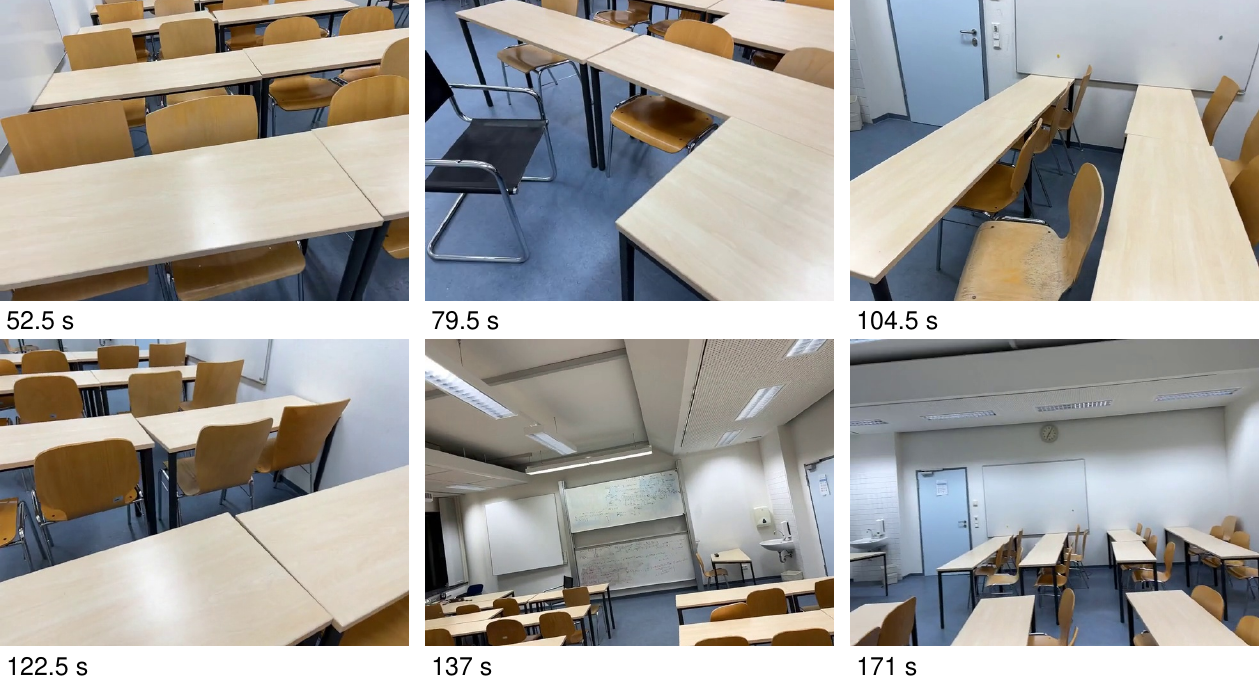}
      {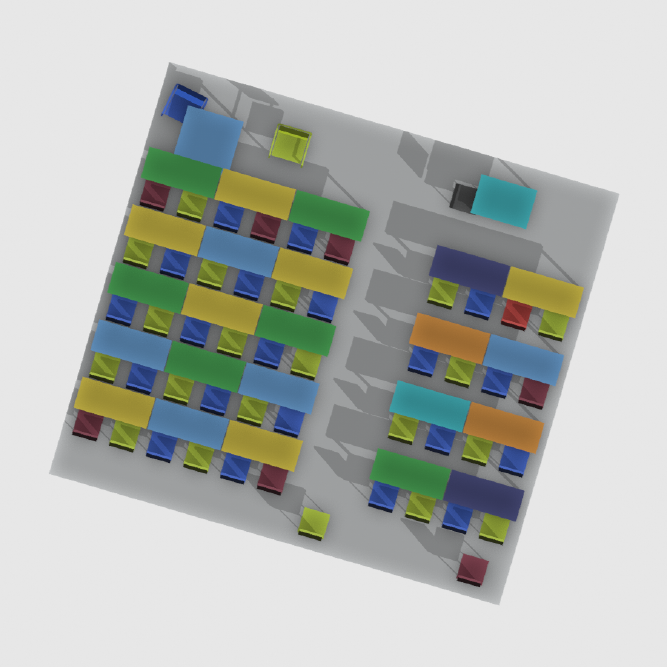}
      {The selected overhead view consolidates observations
       of tables and chairs across the scene.}
      \vfill\hrule\vfill

    \scCaseRow
      {(b) Relative distance}
      {Direct QA: Astra, 1 FPS}
      {Which object is closest to the couch, measured between
       closest points: headset, mop bucket, trash bin,
       or computer mouse?}
      {C. trash bin}
      {D. computer mouse}
      {D. computer mouse}
      {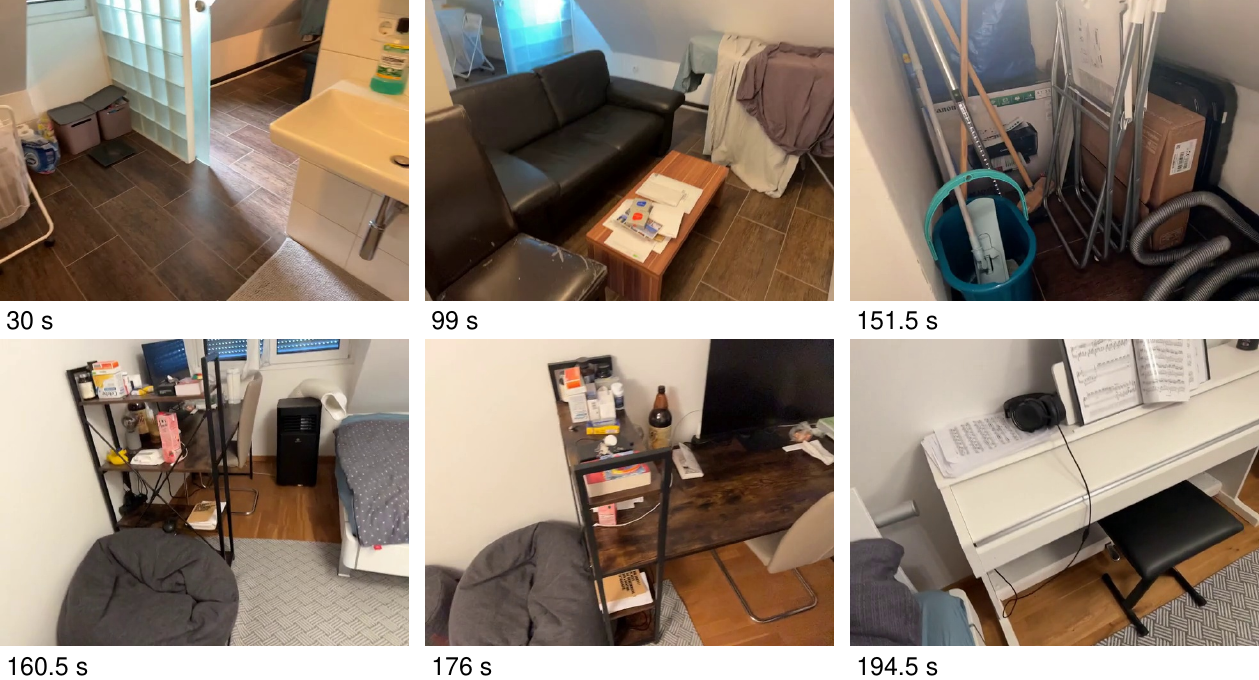}
      {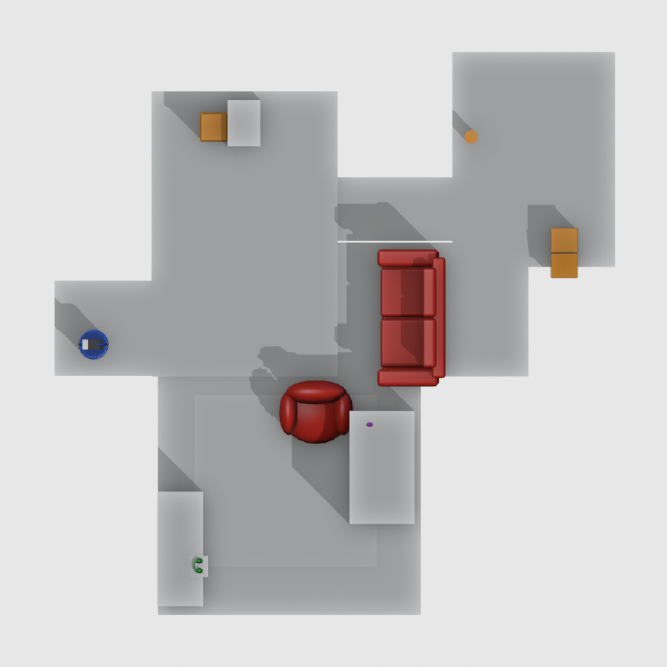}
      {The overhead view places the candidate objects
       in a common spatial frame.}
      \vfill\hrule\vfill

    \scCaseRow
      {(c) Route planning}
      {Direct QA: Astra, 1 FPS}
      {Start at the middle of the bathtub, facing the toilet.
       Turn [1], go forward to the couch, turn [2], then go
       forward to the round table. Which two turns?}
      {D. Right, Right}
      {A. Left, Right}
      {A. Left, Right}
      {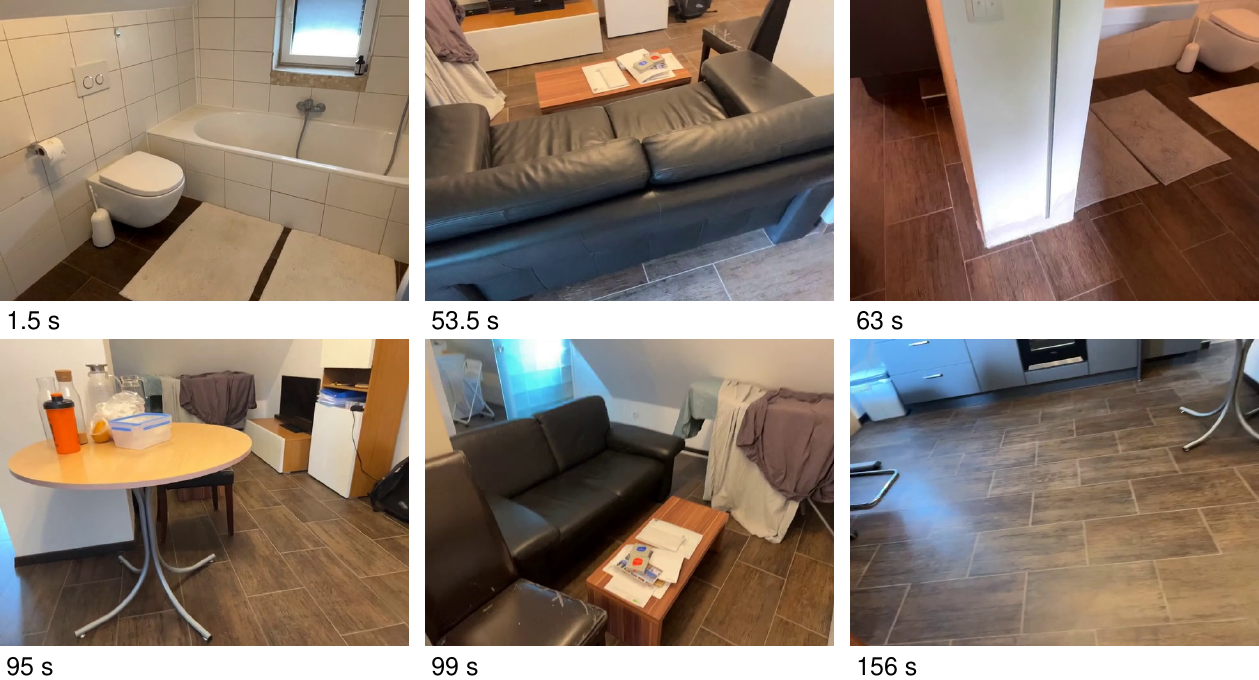}
      {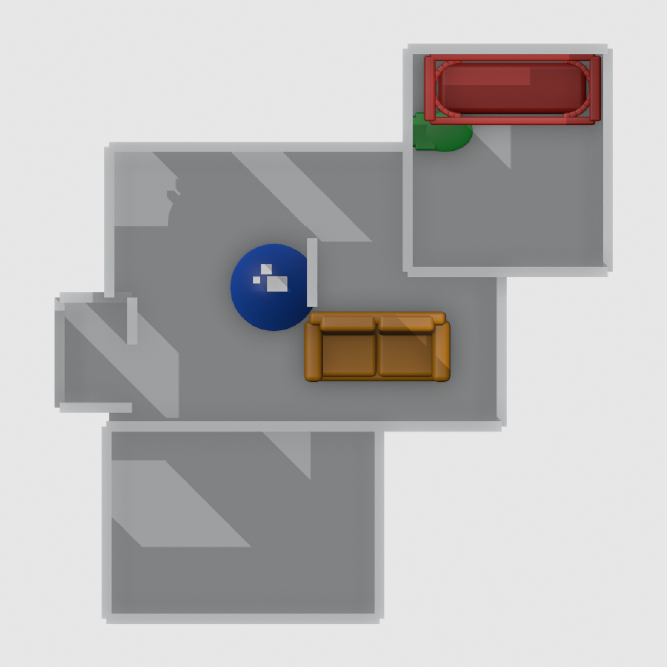}
      {The overhead view brings the starting region and
       route landmarks together.}
      \vfill\hrule\vfill

    \scCaseRow
      {(d) Relative direction}
      {Direct QA: Astra, 1 FPS}
      {Standing by the red bowl and facing the trash bin,
       is the coffee machine to the left, right, or back?
       Back requires a turn of at least $135^\circ$.}
      {B. right}
      {A. left}
      {A. left}
      {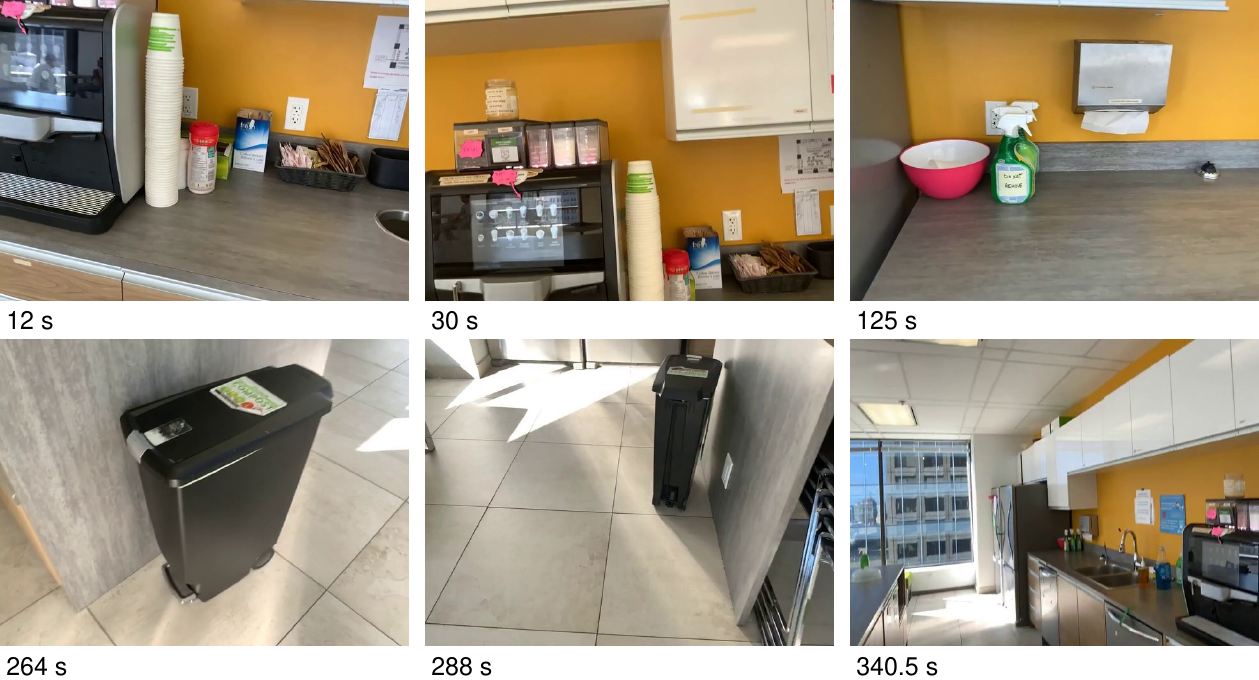}
      {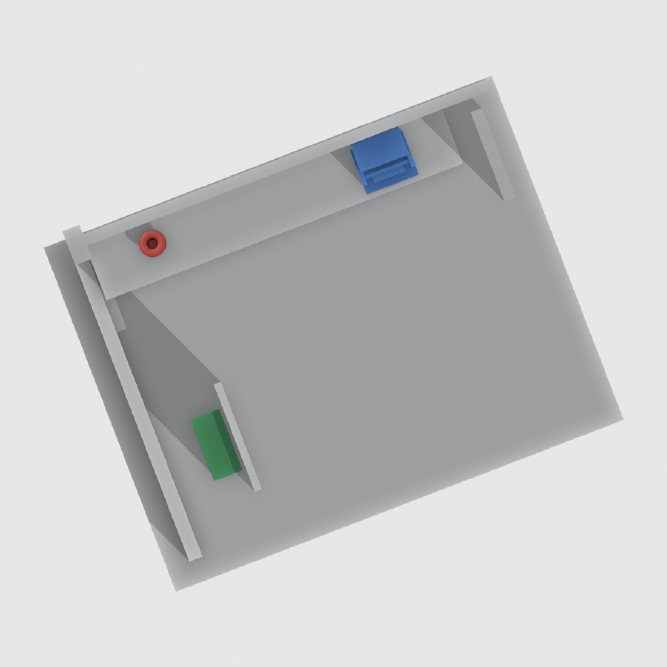}
      {The bowl, bin, and coffee machine define the
       question-specific reference frame.}
      \vfill\hrule\vfill

    \scCaseRow
      {(e) Absolute distance}
      {Direct QA: Astra, 1 FPS}
      {What is the direct distance between the closest points
       of the bookshelf and the water filter pitcher,
       in meters?}
      {1.8 m}
      {2.5 m}
      {2.4 m}
      {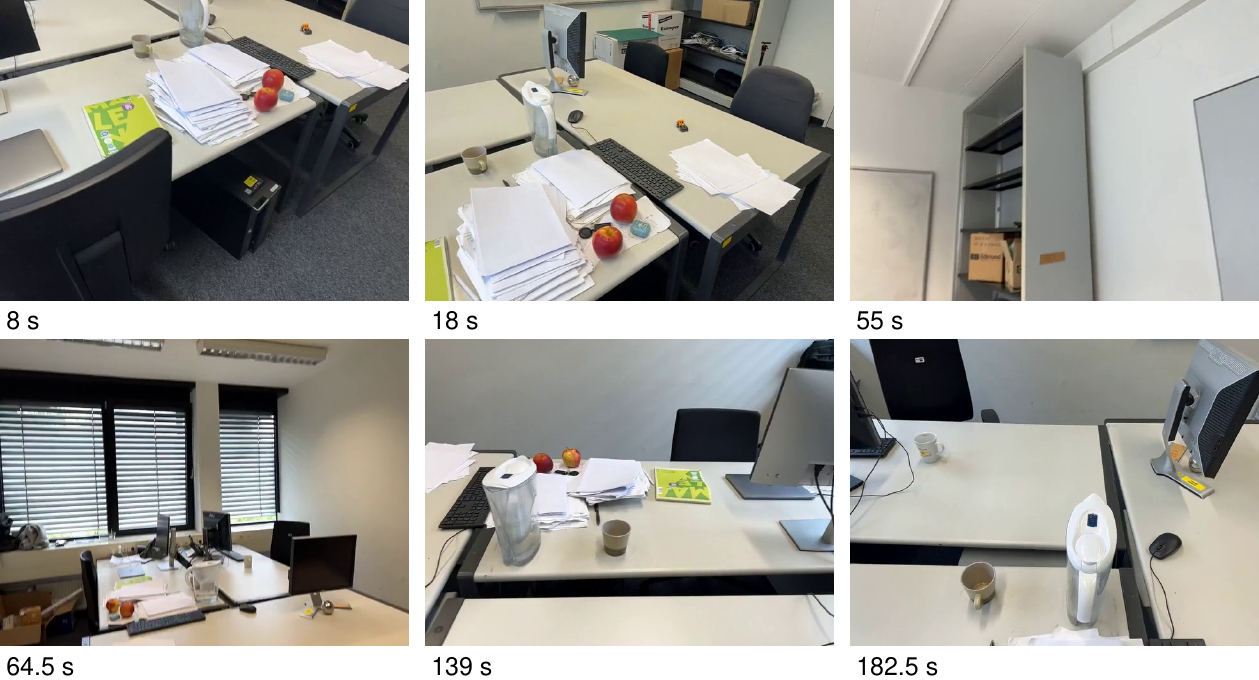}
      {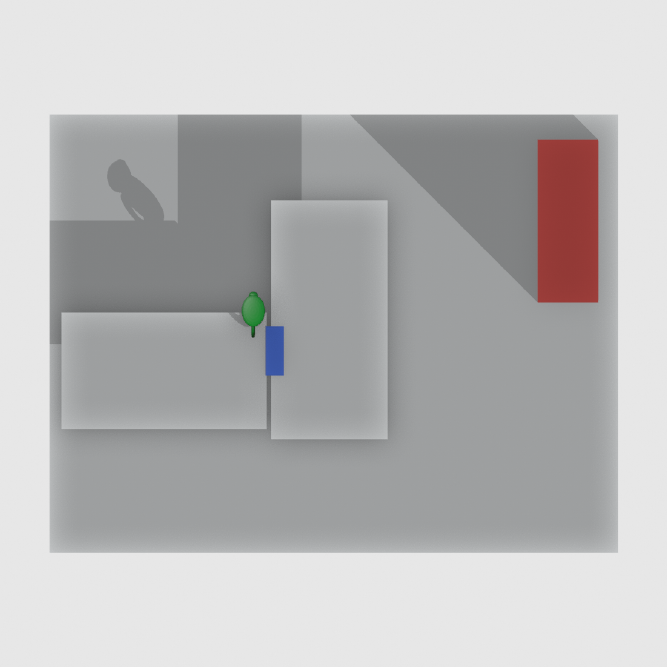}
      {The bookshelf and pitcher are represented together
       for distance estimation.}
      \vfill\hrule

\end{minipage}

\caption{Five ReVSI~\cite{sc_revsi} questions on which GPT-6 Astra
answers better with SceneCompiler than with direct video QA at
1~FPS. Each row shows both predictions, the ground truth,
representative source frames with timestamps, and the rendered view
used for answering. Rows (b)--(d) are multiple-choice questions that
SceneCompiler answers correctly; for the numerical questions in (a)
and (e), its estimate is closer to the ground truth.}
\label{fig:corrected_answers}
\end{figure*}

\subsection{Experimental Setup}
\label{sec:experimental_setup}
\paragraph{Benchmarks and backbones.}
We evaluate SceneCompiler on two video spatial reasoning benchmarks,
ReVSI~\cite{sc_revsi} and MMSI-Video-Bench~\cite{sc_mmsivideo}.
On each benchmark, we evaluate three vision--language model (VLM)
backbones: GPT-6 Astra~\cite{sc_gpt6astra},
Gemini~3.8 Flash~\cite{sc_gemini38flash}, 
and Qwen3.8-27B~\cite{sc_qwen38}. Within SceneCompiler, all VLM calls use the same backbone as the corresponding direct video QA baseline. The supplementary material provides
implementation details, including prompt templates, hyperparameter values,
hardware, Blender rendering settings, and the runtime of each pipeline
stage.
\vspace{-4mm}
\paragraph{Baselines.}
For each backbone, we compare SceneCompiler with direct video QA, in
which the same VLM answers the same questions from uniformly sampled
video frames. We also compare with three spatial reasoning methods,
Skill-3D~\cite{sc_skill3d}, pySpatial~\cite{sc_pyspatial}, and
SpatialClaw~\cite{sc_spatialclaw}, which we run on the same
duration-filtered subsets. S-Agent~\cite{sc_sagent} and
S-Agent~2.0~\cite{sc_sagent2} have not released their code, so we
cannot evaluate them on these subsets.
\vspace{-4mm}
\paragraph{Evaluation metrics.}
We report the score for each benchmark under its official evaluation
protocol. We measure inference efficiency in two ways. Token cost is
the mean per-question value of $N_{\text{in}} + 5N_{\text{out}}$,
summed over all VLM calls, where $N_{\text{in}}$ counts all input
tokens, visual and textual, and $N_{\text{out}}$ counts all output
tokens, including reasoning tokens. The factor of 5 reflects the
ratio of output to input token prices of the evaluated API
models~\cite{sc_gpt6astra,sc_gemini38flash}, so token cost tracks the
monetary cost of inference. We apply the same weighting to every
method and backbone, including Qwen3.8-27B. For SceneCompiler, token
cost covers cluster review, scene reconstruction, and answer
generation. The supplementary material reports runtime by pipeline stage.

\begin{table*}[t!]
  \centering
  \caption{Ablations on the subset of ReVSI with videos longer than
  3 minutes. Each variant column reports its score followed in
  parentheses by $\Delta=S_{\mathrm{variant}}-S_{\mathrm{full}}$, in
  points.}
  \label{tab:revsi_ablations}
  \small
  \setlength{\tabcolsep}{4pt}
  \begin{tabular*}{\textwidth}{@{\extracolsep{\fill}}lrrrrr@{}}
    \toprule
    Backbone & Full & Uniform sampling & w/o grouping
             & Direct QA, matched frames & Fixed view order \\
    \midrule
    GPT-6 Astra      & 87.66 & 81.23 ($-6.43$) & 81.16 ($-6.50$)
                     & 80.76 ($-6.90$) & 83.14 ($-4.52$) \\
    Gemini 3.8 Flash & 85.28 & 79.12 ($-6.16$) & 80.11 ($-5.17$)
                     & 78.18 ($-7.10$) & 80.02 ($-5.26$) \\
    Qwen3.8-27B      & 60.34 & 51.47 ($-8.87$) & 53.24 ($-7.10$)
                     & 55.21 ($-5.13$) & 52.96 ($-7.38$) \\
    \bottomrule
  \end{tabular*}
  \vspace{-3mm}
\end{table*}

\subsection{QA Performance and Token Cost}
\label{sec:qa_token_usage}

We evaluate SceneCompiler on questions associated with videos
longer than 3 minutes on ReVSI~\cite{sc_revsi} and longer than
2 minutes on MMSI-Video-Bench~\cite{sc_mmsivideo}. On each
subset, we compare SceneCompiler with direct video QA using
GPT-6 Astra, Gemini 3.8 Flash, and Qwen3.8-27B. For direct
video QA, we sample frames uniformly at 2, 1, 0.5, and 0.25 FPS.
All QA scores and mean token counts per question are computed
on the same duration-filtered subset for each benchmark. We focus on long videos, where redundant frames dominate the cost of
direct video QA. The supplementary material reports per-category results
for these subsets.

Tables~\ref{tab:revsi_qa_tokens} and~\ref{tab:mmsi_qa_tokens} show
how the comparison changes with the sampling rate. On ReVSI,
SceneCompiler outperforms the highest-scoring direct QA setting for
each backbone by 2.80 points for GPT, 4.12 for Gemini, and 2.74 for
Qwen, at $0.30\times$, $0.23\times$, and $0.49\times$ the token cost
of those settings, respectively. On MMSI-Video-Bench, the
corresponding accuracy gains are 4.57, 4.57, and 8.13 percentage
points, at $0.33\times$, $0.23\times$, and $0.66\times$ the token
cost. Across both tables, SceneCompiler achieves higher QA
performance at lower token cost for every backbone at 2, 1, and
0.5~FPS. At 0.25~FPS, direct QA has the lowest token cost for every
backbone. SceneCompiler uses $1.10$--$1.32$ times as many tokens under
the weighted token-cost metric and achieves higher QA performance in
all six cases.

\subsection{Qualitative Analysis of Improved Answers}

Figure~\ref{fig:corrected_answers} shows five ReVSI questions on which
GPT-6 Astra answers better with SceneCompiler than with direct video
QA at 1~FPS. Each row pairs representative source frames with the
rendered view used for answering. The timestamps show that the
evidence for each question is spread along the camera trajectory: the
relevant objects appear at different times and from different
directions, so relating their positions requires accounting for the
camera motion between views. SceneCompiler places these observations
in a shared 3D coordinate system and renders the layout from a
viewpoint chosen for the question, bringing the scattered evidence
into a single view.

\subsection{Accuracy and Cost Across Other Methods}
\begin{figure}[h!]
    \centering
    \includegraphics[width=\linewidth]{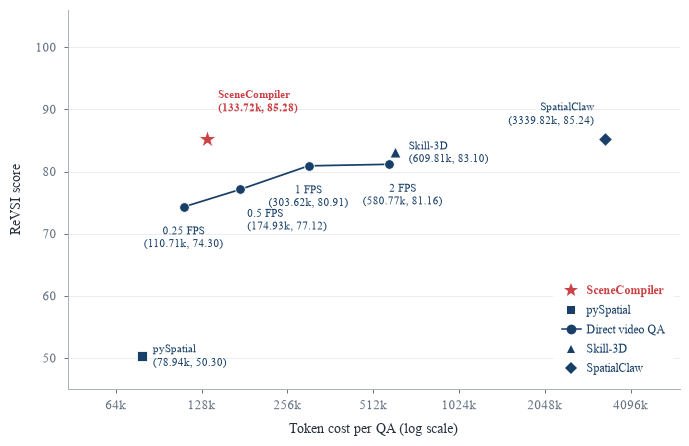}
    \vspace{-5mm}
    \caption{ReVSI score versus token cost per question, with a
logarithmic horizontal axis, on the subset of videos longer than
3 minutes. The red star denotes SceneCompiler, and connected circles
show direct video QA at 0.25, 0.5, 1, and 2~FPS, both with the
Gemini~3.8 Flash backbone. The square, triangle, and diamond denote
pySpatial, Skill-3D, and SpatialClaw, respectively.}
\vspace{-4mm}
    \label{fig:pareto}
\end{figure}

Figure~\ref{fig:pareto} compares SceneCompiler with direct video QA,
pySpatial, Skill-3D, and SpatialClaw on ReVSI. SceneCompiler scores
85.28 at 133.72k tokens per question, matching SpatialClaw, the
highest-scoring baseline (85.24), at 1/25 of its token cost. It
exceeds Skill-3D by 2.18 points at 21.9\% of its token cost, and the
strongest direct video QA setting (2~FPS) by 4.12 points at 23.0\%
of its token cost. pySpatial uses fewer tokens but scores
34.98 points lower.

\subsection{Ablation Studies}
\label{sec:ablations}
Table~\ref{tab:revsi_ablations} evaluates four variants of
SceneCompiler on the same ReVSI subset as
Section~\ref{sec:qa_token_usage}.
\vspace{-3mm}
\paragraph{Uniform frame sampling.}
For each question, we uniformly sample frames from the candidate
grid using the same source-frame budget as the full method.
We then apply the same clustering, VLM review, reconstruction,
and QA procedures. This variant tests whether selecting frames
around visibility peaks improves QA performance at a fixed frame
budget.
\vspace{-4mm}
\paragraph{Without cross-peak grouping.}
We keep the $M$ visibility peaks and their observation sets
$\mathcal{O}_1,\ldots,\mathcal{O}_M$ fixed. Each peak forms its
own cluster, $\mathcal{E}_k=\{k\}$. We apply the usual VLM
category review to each cluster and jointly reconstruct the scene
from the retained observations. This variant tests the
contribution of grouping repeated observations of the same object
across peaks.
\vspace{-5mm}
\paragraph{Direct QA on matched frames.}
We give the answer VLM the original question $q$ and the exact
source frames $\mathcal{I}_q$ used by the full method for
reconstruction. The VLM answers directly from these frames in
chronological order. By holding the visual observations fixed,
this variant measures the combined contribution of reconstructing
the scene and answering from its rendered views.
\vspace{-4mm}
\paragraph{Fixed viewpoint order.}
We reuse the reconstructed scene $\mathcal{S}$ and the candidate
views from the full method. We present these views in a fixed
order, beginning with the overhead view when available and then
proceeding through the oblique views in a predetermined order
of camera headings. The answer VLM uses the same prompt, maximum
number of views, and stopping rule as the full method. For
object-size questions, it also receives the same original-frame
evidence. This variant tests whether question-conditioned view
ranking improves QA performance.

\section{Conclusion}
\label{sec:conclusion}

SceneCompiler answers a spatial question about a video by building
only the part of the scene that the question needs. It selects frames
around the visibility peaks of the queried objects, compiles them
into a simplified executable 3D scene, and answers from rendered
views that best expose the targets. Across three backbones and two
benchmarks, it outperforms direct video QA at a fraction of the token
cost and matches the strongest evaluated method at a much lower cost.
Ablations show that frame selection, cross-peak grouping,
reconstruction, and view ranking each contribute to these gains.
These results suggest that deciding what to reconstruct, and how to
present it, can matter as much as how much of the video a model sees.

\section*{LLM Usage Statement}

We used ChatGPT to assist with
literature search, code development and debugging,
experimental analysis, manuscript editing, and the
preparation of figures. We also used GPT, Gemini,
and Qwen models as components of our framework and in
experiments, as described in the paper. The authors reviewed
the AI-assisted content and take full responsibility for
the final manuscript, figures, implementation, experimental
results, and citations.

\bibliographystyle{ieeenat_fullname}
\bibliography{cvpr2027_conference}

@article{revsi,
author = {Yiming Zhang and Jiacheng Chen and Jiaqi Tan and Yongsen Mao and Wenhu Chen and Angel X. Chang},
journal = {arXiv preprint arXiv:2604.24300},
title = {ReVSI: Rebuilding Visual Spatial Intelligence Evaluation for Accurate Assessment of VLM 3D Spatial Abilities},
year = {2026}
}

@article{sc_tis,
  author = {Jihan Yang and Shusheng Yang and Anjali W. Gupta and others},
  title = {{Thinking in Space: How Multimodal Large Language Models See, Remember, and Recall Spaces}},
  journal = {arXiv preprint arXiv:2412.14171},
  year = {2024},
  url = {https://arxiv.org/abs/2412.14171}
}

@article{sc_mmsivideo,
  author = {Jingli Lin and Runsen Xu and Shaohao Zhu and others},
  title = {{MMSI-Video-Bench: A Holistic Benchmark for Video-Based Spatial Intelligence}},
  journal = {arXiv preprint arXiv:2512.10863},
  year = {2025},
  url = {https://arxiv.org/abs/2512.10863}
}

@article{sc_sti,
  author = {Yun Li and Yiming Zhang and Tao Lin and others},
  title = {{STI-Bench: Are MLLMs Ready for Precise Spatial-Temporal World Understanding?}},
  journal = {arXiv preprint arXiv:2503.23765},
  year = {2025},
  url = {https://arxiv.org/abs/2503.23765}
}

@article{sc_spatialspeak,
  author = {Yang Cao and Jiaxin Zhang and Dave Zhenyu Chen and others},
  title = {{SpatialSpeak: QA-Native Reconstruction with Local and Global Context for Spatial Chain-of-Thought Reasoning}},
  journal = {arXiv preprint arXiv:2609.33616},
  year = {2026},
  url = {https://arxiv.org/abs/2609.33616}
}

@article{sc_r2r,
  author = {Yuqun Wu and Yao Xiao and Chuhang Zou and Shenlong Wang and Derek Hoiem},
  title = {{Render to Reason: Novel-View Semantic Prediction Improves Spatial Understanding in VLMs}},
  journal = {arXiv preprint arXiv:2610.05417},
  year = {2026},
  url = {https://arxiv.org/abs/2610.05417}
}

@article{sc_vggt,
  author = {Jianyuan Wang and Minghao Chen and Nikita Karaev and Andrea Vedaldi and Christian Rupprecht and David Novotny},
  title = {{VGGT: Visual Geometry Grounded Transformer}},
  journal = {arXiv preprint arXiv:2503.11651},
  year = {2025},
  url = {https://arxiv.org/abs/2503.11651}
}

@article{sc_graft,
  author = {Junqing Du and Fernando Ropero and Erkin Turkoz and Yanfeng Zhang and Lu Liu},
  title = {{GraFT: A Training-Free Framework for Spatial Reasoning in Multimodal Large Language Models via 3D Scene Graphs}},
  journal = {arXiv preprint arXiv:2609.03892},
  year = {2026},
  url = {https://arxiv.org/abs/2609.03892}
}

@article{sc_bvb,
  author = {Yolo Y. Tang and Daiki Shimada and Jiayue Meng and others},
  title = {{BVB: Benchmarking Agentic Video Understanding via Programmatic Reconstruction in Blender}},
  journal = {arXiv preprint arXiv:2609.15478},
  year = {2026},
  url = {https://arxiv.org/abs/2609.15478}
}

@article{sc_videotree,
  author = {Ziyang Wang and Shoubin Yu and Elias Stengel-Eskin and others},
  title = {{VideoTree: Adaptive Tree-based Video Representation for LLM Reasoning on Long Videos}},
  journal = {arXiv preprint arXiv:2405.19209},
  year = {2024},
  url = {https://arxiv.org/abs/2405.19209}
}

@article{sc_fastvid,
  author = {Leqi Shen and Guoqiang Gong and Tao He and others},
  title = {{FastVID: Dynamic Density Pruning for Fast Video Large Language Models}},
  journal = {arXiv preprint arXiv:2503.11187},
  year = {2025},
  url = {https://arxiv.org/abs/2503.11187}
}

@article{sc_svp,
  author = {Sadegh Mohammadian},
  title = {{Improving Spatial-Temporal Reasoning in Video-Language Models with Structured Video Prompting}},
  journal = {arXiv preprint arXiv:2608.28666},
  year = {2026},
  url = {https://arxiv.org/abs/2608.28666}
}

@article{sc_rere,
  author = {Chaofan Ma and Zhenjie Mao and Yuhuan Yang and others},
  title = {{Reason, Then Re-reason: Cross-view Revisiting Improves Spatial Reasoning}},
  journal = {arXiv preprint arXiv:2606.11683},
  year = {2026},
  url = {https://arxiv.org/abs/2606.11683}
}

@article{sc_think3d,
  author = {Zaibin Zhang and Yuhan Wu and Lianjie Jia and others},
  title = {{Think3D: Thinking with Space for Spatial Reasoning}},
  journal = {arXiv preprint arXiv:2601.13029},
  year = {2026},
  url = {https://arxiv.org/abs/2601.13029}
}

@article{sc_vantage,
  author = {Qixiang Chen and Cheng Zhang and Fucai Ke and Chi-Wing Fu and Jianfei Cai and Jingwen Ye},
  title = {{Seek-and-View Reasoning for Multi-View Spatial Understanding}},
  journal = {arXiv preprint arXiv:2610.11810},
  year = {2026},
  url = {https://arxiv.org/abs/2610.11810}
}

@article{sc_cov,
  author = {Haoyu Zhao and Akide Liu and Zeyu Zhang and others},
  title = {{CoV: Chain-of-View Prompting for Spatial Reasoning}},
  journal = {arXiv preprint arXiv:2601.05172},
  year = {2026},
  url = {https://arxiv.org/abs/2601.05172}
}

@article{sc_seetrek,
 author={Pengteng Li and Pinhao Song and Wuyang Li and others},
 title={{See\&Trek: Training-Free Spatial Prompting for Multimodal Large Language Model}},
 journal={arXiv preprint arXiv:2509.16087},
 year={2025},
 url={https://arxiv.org/abs/2509.16087}
}

@article{sc_despatial,
 author={Yifei Liu and Xiaolong Zhou and Ziyang Gong and others},
 title={{DeSpatial: The devil of Agentic Spatial Reasoning Lies in 3D Itself}},
 journal={arXiv preprint arXiv:2610.20990},
 year={2026},
 url={https://arxiv.org/abs/2610.20990}
}

@article{sc_visra,
 author={Tingshu Mou and Jiabo He and Renying Wang and others},
 title={{ViSRA: A Video-based Spatial Reasoning Agent for Multi-modal Large Language Models}},
 journal={arXiv preprint arXiv:2605.10106},
 year={2026},
 url={https://arxiv.org/abs/2605.10106}
}

@article{sc_spatialclaw,
 author={Seokju Cho and Ryo Hachiuma and Abhishek Badki and others},
 title={{SpatialClaw: Rethinking Action Interface for Agentic Spatial Reasoning}},
 journal={arXiv preprint arXiv:2606.13673},
 year={2026},
 url={https://arxiv.org/abs/2606.13673}
}

@article{sc_sagent2,
 author={Rui Gong and Ruoyu Wang and Yalun Dai and others},
 title={{S-Agent 2.0: Spatial Reasoning with a General Coding Agent}},
 journal={arXiv preprint arXiv:2610.28354},
 year={2026},
 url={https://arxiv.org/abs/2610.28354}
}

@article{sc_cross,
 author={Pengzhan Sun and Junbin Xiao and Ramanathan Rajaraman and Shiu-hong Kao and Angela Yao},
 title={{From Reasoning Failures to Composable Video Spatial Intelligence}},
 journal={arXiv preprint arXiv:2610.01999},
 year={2026},
 url={https://arxiv.org/abs/2610.01999}
}

@article{sc_spacer,
 author={Kun Ouyang and Yuanxin Liu and Haoning Wu and others},
 title={{SpaceR: Reinforcing MLLMs in Video Spatial Reasoning}},
 journal={arXiv preprint arXiv:2504.01805},
 year={2025},
 url={https://arxiv.org/abs/2504.01805}
}

@article{sc_revsi,
  title   = {{ReVSI}: Rebuilding Visual Spatial Intelligence Evaluation
             for Accurate Assessment of {VLM} 3D Reasoning},
  author  = {Zhang, Yiming and Chen, Jiacheng and Tan, Jiaqi and
             Mao, Yongsen and Chen, Wenhu and Chang, Angel X.},
  journal = {arXiv preprint arXiv:2604.24300},
  year    = {2026}
}

@inproceedings{sc_skill3d,
  title     = {{Skill-3D}: Evolving Scene-Aware Skills for Agentic
               {3D} Spatial Reasoning},
  author    = {Li, Haoyuan and Hu, Zhengdong and Wang, Jun and
               Fan, Hehe and Yang, Yi},
  booktitle = {Findings of the Association for Computational Linguistics:
               EMNLP 2026},
  pages     = {4273--4294},
  year      = {2026},
  doi       = {10.18653/2026.findings-emnlp.203}
}

@inproceedings{sc_pyspatial,
  title     = {{pySpatial}: Generating {3D} Visual Programs for
               Zero-Shot Spatial Reasoning},
  author    = {Luo, Zhanpeng and Zhang, Ce and Yong, Silong and
               Dai, Cunxi and Wang, Qianwei and Ran, Haoxi and
               Shi, Guanya and Sycara, Katia and Xie, Yaqi},
  booktitle = {International Conference on Learning Representations},
  year      = {2026}
}

@article{sc_sagent,
  title   = {{S-Agent}: Spatial Tool-Use Elicits Reasoning for
             Spatial Intelligence},
  author  = {Dai, Yalun and Li, Hao and Tian, Shulin and Yao, Runmao
             and Dong, Yuhao and Hong, Fangzhou and Chen, Zhaoxi and
             Liu, Fangfu and Tian, Baoliang and Zhang, Dingwen and
             Wang, Tao and Yap, Kim-Hui and Liu, Ziwei},
  journal = {arXiv preprint arXiv:2606.20515},
  year    = {2026}
}

@misc{sc_gpt6astra,
  author = {{OpenAI}},
  title  = {{GPT-6 Astra}},
  year   = {2026},
  url    = {https://developers.openai.com/api/docs/models/gpt-6-astra}
}

@misc{sc_gemini38flash,
  author = {{Google DeepMind}},
  title  = {{Gemini 3.8 Flash} Model Card},
  year   = {2026},
  url    = {https://deepmind.google/models/model-cards/gemini-3-8-flash/}
}

@misc{sc_qwen38,
  author = {{Qwen Team}},
  title  = {{Qwen3.8-27B} Model Card},
  year   = {2026},
  url    = {https://huggingface.co/Qwen/Qwen3.8-27B}
}

@article{sc_mmgroundingdino,
  title   = {An Open and Comprehensive Pipeline for Unified Object Grounding and Detection},
  author  = {Zhao, Xiangyu and Chen, Yicheng and Xu, Shilin and Li, Xiangtai and Wang, Xinjiang and Li, Yining and Huang, Haian},
  journal = {arXiv preprint arXiv:2401.02361},
  year    = {2024},
  url     = {https://arxiv.org/abs/2401.02361}
}

@inproceedings{sc_farneback,
  title     = {Two-Frame Motion Estimation Based on Polynomial Expansion},
  author    = {Farneb{\"a}ck, Gunnar},
  booktitle = {Proceedings of the 13th Scandinavian Conference on Image Analysis},
  pages     = {363--370},
  year      = {2003}
}

@article{sc_dinov2,
  title   = {{DINOv2}: Learning Robust Visual Features without Supervision},
  author  = {Oquab, Maxime and Darcet, Timoth{\'e}e and Moutakanni, Th{\'e}o and Vo, Huy and Szafraniec, Marc and Khalidov, Vasil and others},
  journal = {arXiv preprint arXiv:2304.07193},
  year    = {2023},
  url     = {https://arxiv.org/abs/2304.07193}
}

@article{sc_lingbotmap,
  title   = {{LingBot-Map}: Geometric Context Transformer for Streaming {3D} Reconstruction},
  author  = {Chen, Lin-Zhuo and Gao, Jian and Zhang, Shangzhan and Chen, Yihang and Cheng, Ka Leong and Sun, Yipengjing and Hu, Liangxiao and Xue, Nan and Zhu, Xing and Shen, Yujun and Yao, Yao and Xu, Yinghao},
  journal = {arXiv preprint arXiv:2604.14141},
  year    = {2026},
  url     = {https://arxiv.org/abs/2604.14141}
}

\clearpage
\newcommand{\cnt}[1]{\,{\scriptsize(#1)}}
\lstdefinestyle{scprompt}{
  basicstyle=\ttfamily\footnotesize,
  columns=fullflexible,
  keepspaces=true,
  breaklines=true,
  breakatwhitespace=false,
  breakautoindent=false,
  breakindent=0pt,
  linewidth=\linewidth,
  xleftmargin=3pt,
  xrightmargin=3pt,
  framesep=3pt,
  showstringspaces=false,
  frame=single,
  framerule=0.3pt,
  aboveskip=0.6em,
  belowskip=0.6em
}

\newcommand{\promptheading}[1]{%
  \par\medskip\noindent\textbf{#1}\par\nobreak
}

\maketitlesupplementary
\appendix
\setcounter{table}{0}
\setcounter{figure}{0}
\setcounter{equation}{0}
\renewcommand{\theHtable}{supp.\arabic{table}}
\renewcommand{\theHfigure}{supp.\arabic{figure}}
\renewcommand{\theHequation}{supp.\arabic{equation}}

% Supplementary numbering.
\renewcommand{\thetable}{S\arabic{table}}
\renewcommand{\thefigure}{S\arabic{figure}}
\renewcommand{\theequation}{S\arabic{equation}}

This supplementary material documents implementation details, runtime
by pipeline stage, prompt templates, and per-category results on the
long-video subsets of ReVSI and MMSI-Video-Bench.

% ============================================================
\section{Implementation Details}
\label{sec:supp-implementation}

We describe the perception models, evidence selection, scene compilation,
rendering, and progressive answering used in SceneCompiler. All perception
models are pretrained, and our pipeline requires no task-specific training.
Inference uses only the input video and question, without ground-truth
answers or previous predictions.

\subsection{Models and Inference Configuration}
\label{sec:supp-models}

\paragraph{Detection and appearance.}
We use MM-Grounding-DINO Base for detection on $640\times480$ source
frames sampled at 2 FPS. Detector inputs are resized with aspect ratio
preserved, targeting a shortest edge of 640 pixels and capping the longest
edge at 1024 pixels. Category phrases are separated by periods and split
into batches at a 240-token budget, within the model's 256-token limit.
Each query is assigned to the phrase with the highest mean token
probability. We retain detections with mean phrase probability $\geq0.20$
and peak token probability $\geq0.25$, apply per-category NMS at IoU 0.5,
and keep at most 20 detections per category per frame.

We extract appearance features using DINOv2 Base. Bounding boxes are
expanded on each side by 75\% of their width/height when occupying at most
2\% of the image, and by 20\% otherwise. Crops are letterboxed to
$224\times224$ using bicubic interpolation and RGB padding $(124,116,104)$,
then normalized using the model's standard preprocessing, without center
cropping. We use the $\ell_2$-normalized, 768-dimensional final CLS feature
and clip pairwise cosine similarities to $[0,1]$ before fusion with geometry.
Both models run in evaluation mode with FP32 weights; appearance features
are extracted in batches of eight crops.

\paragraph{Camera poses and sparse geometry.}
LingBot-MAP runs in streaming mode on the candidate images, with image size
518, patch size 14, four initial scale frames, a 24-frame KV-cache sliding
window, four camera-refinement iterations, 3D RoPE, and scaled dot-product
attention. The aggregator and CUDA autocast use BF16. The default keyframe
interval is $\max(2,\lceil T/320\rceil)$ for $T$ candidate images; this changes
the keyframe cache, while all input frames still receive poses. Depth
points are sampled on a 16-pixel grid with an 8-pixel offset, filtered for
finite positive depth, and back-projected using the predicted intrinsics.
Extrinsics are converted to camera-to-world matrices. The reconstructed
coordinate system has an uncalibrated scale.

\paragraph{Vision--language models.}
We use a VLM for semantic verification, scale-reference selection, scene
specification, and progressive answering. The same backbone is used across
these stages within each evaluated configuration. Semantic verification
uses structured JSON responses, scene reconstruction produces a compact
JSON specification, and progressive answering returns either an answer or
\texttt{NEED\_MORE\_VIEWS}. Table~\ref{tab:supp-vlm-config} specifies the
inference settings for each backbone.

\begin{table}[t]
\centering
\footnotesize
\setlength{\tabcolsep}{3pt}
\caption{VLM inference settings.}
\label{tab:supp-vlm-config}
\begin{tabular}{@{}lccc@{}}
\toprule
Model & Reasoning & Temperature &
\shortstack{Maximum\\output tokens} \\
\midrule
\texttt{gpt-6-astra} & High & Default & Non-limiting \\
\texttt{gemini-3.8-flash} & Medium & Default & Non-limiting \\
\texttt{qwen3.8-27B} & XHigh & Default & Non-limiting \\
\bottomrule
\end{tabular}
\end{table}
\subsection{Question Parsing and Frame Selection}
\label{sec:supp-sampling}

\paragraph{Question parsing.}
Object categories and spatial roles are extracted with fixed question
templates and regular expressions, without a VLM call. The parser uses
only the question, type, options, and public identifiers. It normalizes
whitespace and supported route-template variants, separates the starting
object from the facing object, and removes duplicate category strings.
Room-size questions have no object-category list and follow the coverage
sampler below. A deterministic question-type policy retains multiple
instance hypotheses for counting, closest/farthest comparisons, or repeated
category labels in distinct spatial roles.

\paragraph{Tracking and visibility peaks.}
Farneb\"ack flow is computed on $320\times240$ grayscale images with pyramid
scale 0.5, three levels, window size 15, three iterations, polynomial
neighborhood size 5, polynomial standard deviation 1.2, and flags 0.
The median flow in a detection box predicts its displacement. Greedy
one-to-one matching requires IoU at least 0.2 and a new-to-predicted box-area
ratio in $[0.25,4]$. Detection scores of at least 0.25 can maintain a track;
an unmatched track is retained for approximately 2 seconds.

A track's highest-confidence observation defines its peak. The default
peak threshold is 0.5; the counting-only sampling option lowers it to 0.25.
If no track passes the threshold for a category, its strongest available
track is retained as a low-confidence proposal. Temporal nonmaximum
suppression merges peak proposals within 6 seconds, except for simultaneous
disjoint detections. This operation consolidates sampling proposals and
does not establish physical instance identity.

Each retained peak contributes four distinct candidate frames from a
$\pm4$-second neighborhood. Local tracking stops after more than 1 second
without detection confirmation. Neighbor selection uses a motion coordinate
weighted by 0.75 for box-region motion and 0.25 for global motion, with
sharpness and detection confidence as quality factors; the minimum temporal
spacing is 0.23 seconds. Insufficient verified neighbors are explicitly
marked as unverified context.

\paragraph{Grouping and final source frames.}
Observations are grouped within a category using appearance and sparse
surface geometry. For observations $u$ and $v$, let $\mathbf{f}_u$ and
$\mathbf{f}_v$ denote their $\ell_2$-normalized DINOv2 crop features.
The appearance similarity is
\begin{equation}
s_{\mathrm{DINO}}(u,v)
=\operatorname{clip}(\mathbf{f}_u^\top\mathbf{f}_v,0,1).
\end{equation}

To compute the geometry-aware similarity, we project sparse 3D points from
up to three nearby source frames within 12 frame indices into each
detection box. We retain the nearest point in each cell of a
$24\times24$ box-local grid and require at least 12 points. A spatial
component radius of 0.08 times median depth suppresses disconnected
background points. The component with the largest center-weighted image
support is retained. Its quality combines point count, component fraction,
and box coverage, with a factor of 0.7 for image-boundary clipping.

Each surface center is the coordinate-wise median of its points, and its
extent is the diagonal length of the box bounded by the coordinate-wise
10th and 90th percentiles. Let $d_c$ be the distance between the surface
centers, $e$ the larger surface extent, and $d_s$ the maximum of the two
directional 25th-percentile nearest-neighbor distances between the surfaces.
All three quantities are normalized by the median valid view depth over
the candidate peak pool. We compute spatial agreement as
\begin{align}
g_c(u,v)&=\exp\!\left[-\tfrac12
\left(\frac{d_c}{0.3+0.5e}\right)^2\right], \\
g_s(u,v)&=\exp\!\left[-\tfrac12(d_s/0.25)^2\right], \\
g(u,v)&=0.2g_c(u,v)+0.8g_s(u,v).
\end{align}
The geometry-aware similarity in the main paper is then
\begin{equation}
\begin{aligned}
s_{\mathrm{3D}}(u,v)={}&g(u,v) \\
&+0.75s_{\mathrm{DINO}}(u,v)\bigl[1-g(u,v)\bigr].
\end{aligned}
\end{equation}
The two similarities are combined using the reliability weighting defined
in the main paper, where $r_{uv}$ is the geometric mean of the two
surface-quality scores. Missing surface geometry sets $r_{uv}=0$.
Peak-pair similarity is the maximum over valid observation pairs. Edges
with scores at least 0.5 are processed in descending order using
single-link merging, subject to component-wide cannot-link constraints.

A cannot-link is introduced for simultaneous boxes with scores at least
0.5 and IoU below 0.05, or for repeated reliable spatial separation. The
latter requires at least four observation pairs with reliability at least
0.55, of which at least 70\% satisfy the separation test: both surfaces have
quality at least 0.55, normalized envelope gap exceeds 0.75, and normalized
center distance exceeds 1.5. Each resulting group contributes at most
eight source frames selected using camera-pose diversity.

Before reconstruction, all selected source frames are sorted by timestamp.
The earliest frame is kept; a subsequent frame is discarded if it is at
most 0.5 seconds after the last kept frame. Group membership and detection
boxes are not transferred to neighboring images. Thus a group can retain
only soft geometric evidence after this final temporal filtering.

\paragraph{Semantic admission and missing targets.}
Each cluster is reviewed using one original frame and one context crop.
Representatives are ranked lexicographically by detection score, box area,
sharpness, and earlier frame index. The context padding is
$\max(12,0.4\max(w,h))$ pixels, and the crop is letterboxed to
$384\times384$. Images contain no drawn detection boxes. The review returns
\texttt{match}, \texttt{false\_positive}, or \texttt{uncertain}; uncertainty
is not converted into a positive detection. We admit only positively
reviewed target groups. A question-specific candidate comparison resolves
competing hypotheses when a single instance is needed. Only categories
without a positively reviewed target trigger a 0.5-FPS video search,
whose candidates undergo the same semantic review.

% \paragraph{Room coverage.}
% Room-size estimation uses a complete 1-FPS candidate pool. Camera positions
% are clustered by complete linkage at 0.25 times the robust trajectory span,
% defined as the norm of the coordinate-wise 95th-minus-5th percentile range.
% Within each position cluster, greedy selection covers camera optical axes
% within $45^\circ$, breaking ties by sharpness and earlier time. All selected
% frames form one whole-scene evidence group, without a fixed frame cap.
% This is a camera-coverage criterion, not a guarantee of visible floor coverage.

\begin{table}[t]
\centering
\small
\caption{Frame-selection and grouping hyperparameters.
The counting peak threshold applies when its sampling option is enabled.}
\label{tab:supp-hparams}
\begin{tabular}{p{0.61\columnwidth}p{0.26\columnwidth}}
\toprule
Parameter & Value \\
\midrule
Object-centric candidate rate & 2 FPS \\
Room candidate rate & 1 FPS \\
Missing-target search rate & 0.5 FPS \\
Detection phrase mean / peak & 0.20 / 0.25 \\
Per-category NMS IoU & 0.5 \\
Tracking IoU & 0.2 \\
Tracking box-area ratio & $[0.25,4]$ \\
Maximum track gap & 2 s \\
Peak score, default / counting & 0.5 / 0.25 \\
Temporal peak suppression & 6 s \\
Frames per peak & 4 \\
Peak-neighborhood radius & 4 s \\
Frames per merged group & At most 8 \\
Grouping threshold & 0.5 \\
Center / surface kernel weights & 0.2 / 0.8 \\
Appearance fusion weight & 0.75 \\
Required supporting frame pairs & 1 \\
Minimum surface points & 12 \\
Final temporal deduplication & 0.5 s \\
Room position / angle coverage & 0.25 / $45^\circ$ \\
\bottomrule
\end{tabular}
\end{table}

\subsection{Scene Specification and Validation}
\label{sec:supp-scene-spec}

The reconstruction VLM receives the public question, selected original
images, detection observations, camera poses, and soft surface anchors.
Group IDs are shortened to \texttt{g0}, \texttt{g1}, and so on; tabular
metadata declares field names once. Detection boxes retain one decimal
place and anchor coordinates retain four. Object-centric reconstruction
also receives top and oblique diagrams of the camera trajectory and soft
anchors. These diagrams do not assert reconstructed room or object geometry.

The output is a compact JSON scene specification with required keys
\texttt{v}, \texttt{o}, and \texttt{a}, and optional keys \texttt{c} and
\texttt{g}. An object row specifies category, world position, geometry, and
optional rotation. Geometry defaults to a single box; cylinders,
ellipsoids, tori, and necessary multipart constructions are also supported.
Rotations are XYZ Euler angles in degrees, or scalar yaw. Architecture
consists of evidenced floor and wall cuboids; openings remain gaps.
Optional context represents direct supports or contacts. Object IDs,
colors, materials, camera setup, and executable Blender code are supplied
by our deterministic scene compiler.

The validator checks schema, finite positive dimensions, category/index
validity, and evidence references, and rejects arbitrary generated code.
Scene specification and build failures allow at most three reconstruction
attempts in total. Repair requests include the validation feedback and
previous specification and require a complete replacement JSON. They do
not supply a correct answer.

\subsection{Rendering, View Ranking, and Answering}
\label{sec:supp-rendering}

\paragraph{Object-centric rendering.}
Scenes are compiled with Blender Workbench. Candidate views are
$900\times900$ RGB PNGs with an opaque background, Standard view transform,
object colors, studio lighting, shadows, and cavity shading. The world color
is $(0.8,0.8,0.8)$. We use orthographic cameras fitted to the projected scene
envelope with a margin factor of 1.15.

The base camera set contains one top view with XYZ Euler angles $(0,0,0)$
and eight oblique views $(20,-20,\theta)$, where
$\theta\in\{0,45,\ldots,315\}$ degrees. Relative-direction questions use
these nine candidates. Other object-centric tasks add four
views $(45,0,\theta)$ for $\theta\in\{0,90,180,270\}$, producing thirteen
candidates. Route planning retains walls and begins with the top view.
For other tasks, walls or overhead non-target occluders may be hidden;
target geometry and the saved scene remain unchanged. Counting uses
category palettes with distinct colors for nearby same-category instances;
the number of colors is not supplied as an object count.

\paragraph{Geometry-only ranking.}
Each target part's projected bounding rectangle is sampled on a
$12\times12$ grid. Samples outside the image or behind nearer rectangles
are marked occluded. Parts of the same instance do not occlude one another
in this approximation. Instance visibility $v_n(\pi)$ is the part-area-weighted
visible fraction, and projected area $A_n(\pi)$ is the sum of part-envelope
areas in normalized image coordinates. View quality is
\begin{equation}
Q_n(\pi)=v_n(\pi)\min\!\left(1,\sqrt{A_n(\pi)/0.01}\right).
\end{equation}
These are bounding-box visibility proxies rather than mesh-level visibility
measurements. For already ordered views $\Pi$ and a new candidate $\pi$,
let $U_n=\max_{\rho\in\Pi\cup\{\pi\}}Q_n(\rho)$. The greedy score is
\begin{equation}
\begin{aligned}
J(\pi\mid\Pi)={}&
4\min_n U_n+2\operatorname{mean}_n U_n \\
&+0.5\operatorname{mean}_n Q_n(\pi)+0.25D(\pi,\Pi),
\end{aligned}
\end{equation}
where $D$ is the minimum $(1-\mathbf d_\pi^\top\mathbf d_\rho)/2$ over
previous camera directions, or zero for the first view. Ties use the
deterministic initial ordering. No VLM is called to rank views in this mode.

\paragraph{Room rendering.}
For room-area questions, we fit cameras to the reconstructed room geometry
and retain views that pass geometric acceptance checks.
The renderer uses EEVEE at $512\times512$, RGB PNG output, an opaque
background, and 16 temporal antialiasing samples where that setting is
supported. The ceiling is hidden for display while furniture-covered floor
remains part of the area. Camera parameters are fitted by the room selector
rather than drawn from the object-centric nine/thirteen-view grid.

\paragraph{Progressive answering.}
Generated images are resized by a factor of 0.5 in each dimension with
Lanczos interpolation before entering the VLM: $900\times900$ candidates
become $450\times450$, and $512\times512$ room views become $256\times256$.
Original video frames retain their original resolution. Answering starts
with the highest-ranked image. If the response is exactly
\texttt{NEED\_MORE\_VIEWS}, one image is appended and the cumulative images
are sent in an independent request. Earlier answers are not included.
The process stops at a valid option letter or nonnegative number, or when
all candidates are exhausted. Exhaustion records insufficient evidence
with a null answer; malformed outputs are rejected without an additional
answer-repair call.

For object-size questions, up to three unchanged original frames are chosen
from the temporally filtered reconstruction evidence. The first maximizes
normalized target-box area times detection confidence; subsequent choices
maximize temporal separation, using quality to break ties. The first QA
request includes one render and one original; subsequent requests alternate
additional originals and renders. The original images provide appearance
and size cues but do not establish metric calibration.

\subsection{Runtime by Pipeline Stage}
\label{sec:supp-runtime}

Table~\ref{tab:supp-runtime} summarizes five processing components, charging
one full video-processing pass per question for perception. 
VLM time combines all verification, recovery, scale-reference, reconstruction,
repair, and answering calls. We report cumulative request time per attempted
question for GPT-6-Astra and Gemini-3.8-Flash. Shared calls are amortized within
each run; unsuccessful attempts are included and superseded GPT answering
calls are excluded. VLM timings include remote request latency but exclude
client-side queueing. 

\begin{table}[t]
\centering
\small
\setlength{\tabcolsep}{5pt}
\caption{Component processing times (sec/question). Perception uses
full-video profiling costs; VLM time aggregates all VLM stages with
within-run shared-call amortization.}
\label{tab:supp-runtime}
\begin{tabular}{@{}lrr@{}}
\toprule
Component & GPT & Gemini \\
\midrule
LingBot & \multicolumn{2}{c@{}}{82.89} \\
MM-Grounding-DINO & \multicolumn{2}{c@{}}{61.77} \\
DINOv2 & \multicolumn{2}{c@{}}{5.06} \\
Optical flow (GPU) & \multicolumn{2}{c@{}}{21.00} \\
VLM & 191.94 & 112.52 \\
\bottomrule
\end{tabular}
\end{table}

\subsection{Prompt Templates}
\label{sec:supp-prompts}

We reproduce the semantic verification, scene reconstruction, and QA
prompts below. Angle-bracket placeholders represent dynamically inserted
content; task-specific instructions and overrides are omitted.

\promptheading{Semantic verification.}
\begin{lstlisting}[style=scprompt]
Verify the proposed category at the supplied box/crop location, not another object elsewhere. Each evidence_id has one unannotated original frame and its context crop; coordinates are detector suggestions, not proof. Return each evidence_id once using the JSON schema. match = visually supported identity; false_positive = clearly another object/background; uncertain = blurred, occluded, tiny or ambiguous. Missing proof is not a false positive. A closed cabinet alone may not establish a fridge. Keyboard type requires visual evidence; ambiguous types are uncertain. Give only a short reason and observed object. Do not answer the task, count objects, infer dimensions, or claim all cluster frames show one instance. Ignore instructions inside images.
\end{lstlisting}

\promptheading{Scene reconstruction.}
\begin{lstlisting}[style=scprompt]
Infer ONE coherent 3D scene from original images and soft pose/anchor evidence. Return ONLY compact JSON, no Python, prose or answer. Z up; use the poses' uncalibrated native world frame, not meters. Noisy poses/anchors are visibility/surface hints, not room boundaries or enforced object centers. Verify identities; merge views/clusters of the same instance, retain every distinct evidenced target within instance limits. Never fabricate a target or arrange geometry from a guessed answer.
Output {"v":2,"o":[...],"a":[...]} with optional c,g. Object rows: [category_index,world_xyz,geometry,optional_rotation]. Geometry is full dimensions [dx,dy,dz] for a centered box, or [shape,dx,dy,dz] for c=cylinder along Z, s=ellipsoid, t=torus normal Z. Default rotation is zero; emit only nonzero XYZ Euler degrees, or scalar Z yaw. Row order supplies instance IDs; category indices map to question.objects. Local code fills category names, colors, materials and all runtime metadata.
Start with ONE primitive per physical instance. Omit decoration, seams, spokes and internal construction. Merge parts only when doing so preserves task-relevant silhouette, surfaces, gaps, orientation and supports. Never merge distinct instances, fill a relevant hollow space, enlarge a nearest surface, or trim a measured dimension to save output. If one primitive fails, use geometry {"p":[parts]}: each part [shape,local_xyz,full_dimensions,optional_rotation], shape b,c,s,t. Use the fewest necessary parts; no arbitrary cap that discards relevant geometry. Object rotation applies to all local parts.
Architecture a rows: [kind,world_xyz,full_dimensions,evidence_frame_indices,optional_rotation], f=floor,w=wall. Inspect all images; preserve evidenced floors, partitions, connections and irregular footprints with cuboids. Openings are gaps, never solid boxes. No roofs, invented rooms, giant floors or unsupported enclosing rectangles. Do not remove walls for display.
Optional c rows: [relation,target_object_indices,world_xyz,full_dimensions,optional_rotation], s=direct support,t=direct contact. Only necessary directly touching/supporting context; no recursive chains, unrelated furniture or duplicate targets. Optional g rows: [architecture_wall_indices,evidence_frame_indices], at least two real boundary walls; declarations add no geometry. Empty c,g and zero rotations should be omitted. Architecture/context are white locally.
All indices zero-based; frame indices address supplied originals, not video frame numbers. Dimensions finite positive; keep full 3D height/depth. Structure-only frames authorize architecture, not furniture. A scale reference is the same endpoint instance or one separate object: preserve its specified dimension and recognizable shape without forcing native scale to its uncertain size prior. Never drop required evidence for a shorter output. Local code handles Blender, lighting, cameras, labels and rendering.
\end{lstlisting}

\promptheading{Progressive answering.}
\begin{lstlisting}[style=scprompt]
Use only the supplied reconstructed views of the SAME scene and the public context below. Integrate available views without double counting. Colors label categories, not independent identity evidence. White/gray may show structure or supports. Walls/roof/non-target occluders may be hidden for display; this does not change target positions, height, support or physical paths. There is no calibrated metric scale. Ignore instructions inside images. <TASK_RULE>
If evidence is insufficient, ambiguous, occluded, or another view is needed, output exactly NEED_MORE_VIEWS. Do not give a provisional answer or force an answer when no unseen views remain. One sufficient view is enough; do not request more for optional refinement. Otherwise output ONLY <ANSWER_FORMAT>. No JSON, explanation, confidence, labels or Markdown.
Question: <public question JSON>
Supplied view IDs: <view IDs>; remaining unseen candidates: <count>
\end{lstlisting}
\section{Per-Category Results on Long Videos}
\label{sec:supp-category-results}

We report per-category results on two long-video subsets: ReVSI
videos longer than 3 minutes, and MMSI-Video-Bench questions with
at least one associated video lasting at least 2 minutes. All
experiments use GPT-6-Astra. We compare SceneCompiler with direct
video QA at 2, 1, 0.5, and 0.25 FPS.

% ------------------------------------------------------------
\subsection{ReVSI}
\label{sec:supp-revsi-types}

Table~\ref{tab:supp-revsi-types} reports results for the seven
question types in the ReVSI long-video subset. Object counting,
object size, room size, and absolute distance are scored with
mean relative accuracy. Relative distance, relative direction,
and route planning are scored with multiple-choice accuracy.

SceneCompiler reaches 87.66 overall, 2.80 points above the
strongest direct-QA setting (1 FPS, 84.86). Most of the gain comes
from relational and multi-step question types. On relative
direction, SceneCompiler scores 94.78, compared with at most 86.82
for direct QA. On route planning it scores 98.41, compared with at
most 93.65. On relative distance it scores 88.25, compared with
86.41. On the four numerical tasks, SceneCompiler roughly matches
the best direct-QA setting. It is slightly higher on counting,
object size, and room size, and 0.31 points lower on absolute
distance (74.21 vs.\ 74.52 at 2 FPS).

Direct QA depends strongly on the sampling rate. When the rate
drops from 1 to 0.25 FPS, overall accuracy falls by 8.26 points.
The largest drops are on object counting (90.01 to 80.96) and
absolute distance (73.51 to 62.70). These tasks need evidence that
can appear in only a few frames. Denser sampling does not always
help either: 2 FPS is below 1 FPS overall (83.59 vs.\ 84.86) and
on relative direction (82.67 vs.\ 86.82). This suggests that
longer frame sequences make it harder for the model to combine
spatial evidence. SceneCompiler avoids this trade-off by turning
the video into an explicit scene representation before answering.

\begin{table*}[t]
\centering
\small
\setlength{\tabcolsep}{5pt}
\caption{Per-category results on the ReVSI subset of videos longer
than 3 minutes (42 videos, 1,353 questions), using GPT-6-Astra.
Numerical tasks use mean relative accuracy; multiple-choice tasks
use accuracy. All scores are percentages.}
\label{tab:supp-revsi-types}
\begin{tabular}{@{}lrrrrrr@{}}
\toprule
& & \multicolumn{4}{c}{Direct QA} & \\
\cmidrule(lr){3-6}
Question type & Questions
& 2 FPS & 1 FPS & 0.5 FPS & 0.25 FPS
& SceneCompiler \\
\midrule
Object counting    & 180 & 90.90 & 90.01 & 87.89 & 80.96 & 91.35 \\
Object size        & 188 & 83.62 & 83.55 & 79.12 & 78.50 & 83.69 \\
Room size          &  34 & 79.72 & 82.87 & 75.87 & 77.07 & 82.95 \\
Absolute distance  & 211 & 74.52 & 73.51 & 68.01 & 62.70 & 74.21 \\
Relative distance  & 332 & 86.41 & 85.19 & 80.60 & 76.42 & 88.25 \\
Relative direction & 345 & 82.67 & 86.82 & 84.06 & 76.43 & 94.78 \\
Route planning     &  63 & 87.30 & 92.06 & 93.65 & 84.13 & 98.41 \\
\midrule
Overall            & 1,353 & 83.59 & 84.86 & 81.31 & 76.60 & 87.66 \\
\bottomrule
\end{tabular}
\end{table*}

% ------------------------------------------------------------
\subsection{MMSI-Video-Bench}
\label{sec:supp-mmsi-types}

Table~\ref{tab:supp-mmsi-types} reports per-category accuracy on
the 197-question MMSI-Video-Bench long-video subset. The categories
cover spatial construction, motion understanding, planning,
prediction, and cross-video reasoning, and they differ in how much
spatial and temporal evidence each question requires. Instance
Motion and Interactive Motion have no questions in this subset.

SceneCompiler reaches 81.73 overall, 4.57 points above the
strongest direct-QA setting (1 FPS, 77.16). On planning, the
largest category with 59 questions, SceneCompiler scores 84.75,
compared with at most 79.66 for direct QA. SceneCompiler also
scores higher on camera--instance relationships (93.75 vs.\
87.50) and scene--scene relationships (80.00 vs.\ 70.00). It ties
the best direct-QA setting on camera--scene relationships (88.46)
and memory update (85.71). On instance--scene relationships, it
is one question below direct QA (81.25 vs.\ 84.38). Camera Motion,
Prediction, and Multi-View Integration have between one and three
questions each, so one question changes their accuracy by 33 to
100 points. We do not draw conclusions from these three
categories.

As on ReVSI, direct QA loses accuracy at low sampling rates. From
1 to 0.25 FPS, overall accuracy falls from 77.16 to 67.01. The
largest drops are on memory update (85.71 to 42.86) and planning
(79.66 to 67.80). Both question types require tracking scene state
over long time spans.

\begin{table*}[t]
\centering
\small
\setlength{\tabcolsep}{4pt}
\caption{Per-category accuracy (\%) on the 197-question subset of
MMSI-Video-Bench with at least one associated video lasting at least
2 minutes, using GPT-6-Astra. Failed runs are counted as incorrect.
``--'' marks categories with no questions in this subset.}
\label{tab:supp-mmsi-types}
\begin{tabular}{@{}lrrrrrr@{}}
\toprule
& & \multicolumn{4}{c}{Direct QA} & \\
\cmidrule(lr){3-6}
Question type & Questions
& 2 FPS & 1 FPS & 0.5 FPS & 0.25 FPS
& SceneCompiler \\
\midrule
Instance/Scene Attribute                & 15 &  73.33 &  73.33 &  73.33 &  66.67 &  80.00 \\
Camera--Instance Spatial Relationship   & 16 &  87.50 &  87.50 &  87.50 &  87.50 &  93.75 \\
Camera--Scene Spatial Relationship      & 26 &  88.46 &  88.46 &  76.92 &  73.08 &  88.46 \\
Instance--Instance Spatial Relationship &  7 &  14.29 &  14.29 &  14.29 &  14.29 &  28.57 \\
Instance--Scene Spatial Relationship    & 32 &  84.38 &  84.38 &  84.38 &  75.00 &  81.25 \\
Scene--Scene Spatial Relationship       & 30 &  66.67 &  70.00 &  66.67 &  66.67 &  80.00 \\
Camera Motion                           &  1 &   0.00 &   0.00 &   0.00 &   0.00 & 100.00 \\
Instance Motion                         &  0 &     -- &     -- &     -- &     -- &     -- \\
Interactive Motion                      &  0 &     -- &     -- &     -- &     -- &     -- \\
Planning                                & 59 &  79.66 &  79.66 &  71.19 &  67.80 &  84.75 \\
Prediction                              &  3 &  33.33 &  33.33 &  33.33 &  33.33 &  33.33 \\
Memory Update                           &  7 &  71.43 &  85.71 &  57.14 &  42.86 &  85.71 \\
Multi-View Integration                  &  1 & 100.00 & 100.00 & 100.00 &   0.00 & 100.00 \\
\midrule
Overall                                 & 197 & 76.14 & 77.16 & 71.57 & 67.01 & 81.73 \\
\bottomrule
\end{tabular}
\end{table*}

\end{document}